\documentclass[letterpaper]{article} %
\usepackage[preprint]{aaai2027}
\usepackage[hyphens]{url}  %
\usepackage{graphicx} %
\usepackage{natbib}  %
\usepackage{caption} %
\usepackage{booktabs}
\usepackage{amsmath,amssymb,amsfonts,amsthm}
\usepackage{mathtools}
\usepackage{algorithm}
\usepackage{algorithmic}
\usepackage{tabularx}

\newtheorem{definition}{Definition}
\newtheorem{proposition}{Proposition}
\newtheorem{theorem}{Theorem}
\newtheorem{lemma}{Lemma}
\newtheorem{corollary}{Corollary}
\newtheorem{remark}{Remark}
\newtheorem{assumption}{Assumption}

\DeclareMathOperator*{\argmin}{arg\,min}

\DeclareMathOperator{\diag}{diag}

\newcommand{\simplex}{\Delta_K}
\newcommand{\eps}{\varepsilon}

\title{A Structural Theory of Actor--Critic Decoupling\\
in Federated Offline Reinforcement Learning}
\author{
    Haowen Lan\textsuperscript{\rm 1},
    Nan Yang\textsuperscript{\rm 2}\thanks{Corresponding authors.},
    Dong Yuan\textsuperscript{\rm 1}\footnotemark[1]
}
\affiliations{
    \textsuperscript{\rm 1}The University of Sydney\\
    \textsuperscript{\rm 2}University of Southern Queensland\\
    hlan9232@sydney.edu.au, nan.yang@unisq.edu.au, dong.yuan@sydney.edu.au
}

\begin{document}

\maketitle

\begin{abstract}
Federated offline actor--critic methods commonly reuse a single client-weight
vector for both value estimation and policy improvement, implicitly treating
client importance as universal across the two modules. We show that client
value is instead target-relative: because the critic and actor learn against
different population targets, these targets can induce different, and even
reversed, rankings over the same heterogeneous clients. We formalize client
value through module specific one round update errors. Under mean-orthogonal
client errors, a shared aggregation vector is optimal for both modules if and
only if the critic and actor error profiles are proportional. On an explicit FORL family indexed by a target specialization parameter
\(e\), even the oracle-best shared vector incurs an \(\Omega(1/e)\)
worst-module penalty relative to module-specific aggregation. The gap therefore
reflects a restriction of the decision space rather than a lack of information.
We next characterize the identifiability of intrinsic profiles from
communicated update differences. With \(R\) independent replicated transcripts,
the profiles are recovered at an \(R^{-1/2}\) rate, while the induced excess
aggregation risk decays as \(O(R^{-1})\). Using full second-moment matrices, we
establish guarantees that remain valid under correlated client errors. For
ordinary local SGD without
transcript replication, we derive client-local trajectory certificates and
show that their ability to recover target relative weights depends on
projective rather than absolute calibration. Together, these results establish
target-relative weighting as a structural and statistically recoverable
principle for federated actor--critic aggregation.
\end{abstract}

\section{Introduction}
\label{sec:intro}

Offline interaction data are often decentralized across robot fleets,
vehicles, or hospitals, while privacy or ownership constraints prevent pooling
trajectories. Federated offline reinforcement learning (FORL) trains from
these static client datasets, whose heterogeneous behavior and coverage cannot
be repaired through exploration.

Can one client have one universal value for both actor and critic
aggregation? The two modules learn against different population targets: broad
coverage supports Bellman regression over the federation occupancy, while
narrow high-advantage data can be more useful for policy improvement. Yet
standard federated aggregation optimizes one notion of client importance and
reuses it across the
model~\citep{mcmahan2017communication,li2020federated,
karimireddy2020scaffold,reddi2021adaptive}, implicitly requiring the actor and
critic client-error profiles to induce the same weighting. We ask when this
assumption is valid, what it costs when it fails, and whether target-relative
weights can be recovered from finite federated observations. By actor--critic
\emph{decoupling} we mean allowing the critic and actor client-weight vectors
\(w_Q\) and \(w_\pi\) to differ in aggregation, not decoupling the two
architectures, update schedules, or representations. All our guarantees
concern one-round module-wise aggregation risk; turning them into statements
about multi-round policy return needs actor--critic contraction and
target-drift control, which we leave open (App.~L1.3).

\begin{figure*}[!t]
\centering
\includegraphics[width=\textwidth]{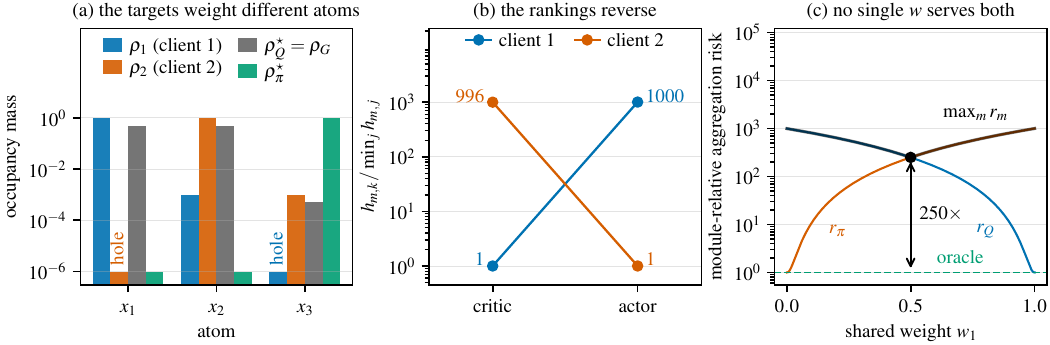}
\caption{Target-relative client value at specialization \(e=10^{-3}\); all
values are exact finite sums. The two clients match in sample size, local
controls, noise, and federation weight, and the critic target is the federation
occupancy.
\textbf{(a)}~The critic and actor targets weight different regions of the same
federated data, and each client has a coverage hole where the \emph{other}
module's target concentrates. \textbf{(b)}~After module-wise normalization the
intrinsic client-error rankings reverse: the critic prefers client~\(1\) by
\(996\times\), the actor prefers client~\(2\) by \(1000\times\).
\textbf{(c)}~The module optima lie at opposite endpoints of the two-client
weight simplex. The best shared vector therefore has worst-module relative
risk \(250\), where risk is normalized by the module-specific oracle (dashed
level \(1\)). This scale-invariant ratio diverges as \(e\downarrow0\)
(Theorem~\ref{thm:no_universal}).}
\label{fig:concept}
\end{figure*}

For module \(m\in\{Q,\pi\}\) and client \(k\), we formalize client value by the
one-round update error
\(h_{m,k}=\mathbb E\|\widehat\Delta^{\mathrm{loc}}_{m,k}
-\Delta_m^\star\|^2\), the mean-squared gap between the client's local update
and the ideal module update; smaller \(h_{m,k}\) means greater value.
Figure~\ref{fig:concept} isolates target mismatch in a legal FORL instance:
sample size, controls, noise, and federation weights match, and the critic
target remains the federation mixture, but the two targets emphasize different
regions and reverse the client rankings.

Our contributions are:
\begin{itemize}
    \item \textbf{Target-relative weighting and the structural price of sharing.}
    Matched-control FORL witnesses isolate target geometry as the cause of
    reversed actor and critic rankings. Under mean orthogonality, sharing is
    lossless iff \(h_Q\propto h_\pi\), with a closed-form price; on a
    relabeling-closed family, its worst-module penalty is \(\Omega(1/e)\).

    \item \textbf{Finite-sample recovery from replicated transcripts.}
    Leave-one-out inversion recovers the module-specific optimum from \(R\)
    replicated transcripts, with \(R^{-1/2}\) profile error and \(O(R^{-1})\)
    excess risk. The resulting server rule preserves the \(\Omega(1/e)\)
    separation at a finite replicate threshold derived from an exact
    coefficient-of-variation identity.

    \item \textbf{Correlated-error transfer and client-local certificates.}
    A relative-conditioning bound covers correlated client errors. Under
    ordinary local SGD, trajectory certificates construct target-relative
    weights from each client's local trajectory samples, with deviations from the
    intrinsic optimum split into finite-sample estimation and projective
    calibration.
\end{itemize}
Proofs and supplementary results appear in the appendices (App.~A1--L1).

\section{Related Work}
\label{sec:related}

\paragraph{Federated offline RL.}
FRL extends federated learning to sequential decision-making with private
local trajectories~\citep{qi2021federated,zhuo2019federated,fan2021fault}.
In FORL each client holds a fixed dataset, so coverage gaps cannot be repaired
by exploration; recent work studies communication
efficiency~\citep{zhou2024federated}, collaborative single-policy
coverage~\citep{woo2024federated}, mixed-quality
federation~\citep{qiao2026fova}, and ensemble-directed
federation~\citep{rengarajan2024federated}. These works establish
heterogeneity and coverage as central; we ask how the same heterogeneity
induces different client values for two learning targets.

\paragraph{Component-wise aggregation and actor--critic separation.}
FedAvg applies one client-weight vector, typically based on sample
size~\citep{mcmahan2017communication}, while later methods use proximal
regularization, control variates, or adaptive server
optimization~\citep{li2020federated,karimireddy2020scaffold,
reddi2021adaptive}. Layer-wise methods assign component-specific treatment
for personalization or communication~\citep{ma2022layerwised,
lee2023layerwise}, not by learning target. Federated actor--critic work likewise separates
architectures, update schedules, or optimization
mechanisms~\citep{zhu2025single,xie2025actor,qiao2026forler}, with related
theory for policy evaluation, TD learning, and policy gradients under
environment heterogeneity~\citep{khodadadian2022federated,
wang2023federated,zhang2024finite,yang2023federated}. Our question is
orthogonal: when should one client influence actor and critic by the same
amount, and what does enforcing that equality cost? Rules that reuse one client
weight or merit vector for both modules, including FedAvg, FedProx and the
policy-merit weights of FEDORA~\citep{rengarajan2024federated}, fall under the
shared restriction of Theorem~\ref{thm:minimax_separation}.

\paragraph{Trajectory structure and support mismatch in offline RL.}
Offline RL establishes that coverage is target
dependent~\citep{levine2020offline,prudencio2023survey}. Representative
methods constrain policy improvement or regularize value
estimation~\citep{fujimoto2019off,kumar2020conservative,
fujimoto2021minimalist,kostrikov2022offline}, and performance depends on
trajectory quality, coverage, and
composition~\citep{fu2020d4rl,schweighofer2022dataset,yarats2022dont,
zhang2023behavior}. We translate target-dependent coverage into intrinsic
client errors, aggregation optima, and trajectory-derived certificates.

\section{Problem Setup: Target-Relative Client Error}
\label{sec:preliminaries}

\subsection{Federated offline trajectory laws}
We consider \(K\) clients, each holding a private static trajectory dataset.
For client \(k\), a trajectory
\(\tau=(s_0,a_0,r_0,\ldots,s_T)\) follows
\begin{equation}
 \begin{split}
 \mathbb P_k(\tau)
 ={}&
 \rho_{0,k}(s_0)
 \prod_{t=0}^{T-1}
 \big[
 \pi_{b,k}(a_t\mid s_t)\\[-2pt]
 &\quad{}\times
 P_k(s_{t+1}\mid s_t,a_t)
 R_k(r_t\mid s_t,a_t)
 \big].
 \end{split}
 \label{eq:trajectory_factorization}
\end{equation}
Let \(\rho_k(s,a):=d_k^{\pi_{b,k}}(s)\pi_{b,k}(a\mid s)\) be its discounted
state-action occupancy. Let
\(\Delta_K:=\{w\in\mathbb R_+^K:\mathbf1^\top w=1\}\), where \(\mathbf1\)
denotes the all-ones vector. For federation weights \(\alpha\in\Delta_K\),
define \(\rho_G:=\sum_k\alpha_k\rho_k\), the federation occupancy.

\subsection{Two learning targets}
The critic performs Bellman regression over the global offline occupancy
(e.g.\ a fitted-Q critic regresses \(Q_\theta(s,a)\) onto
\(r+\gamma\bar V(s')\) under \(\rho_G\)), so \(\rho_Q^\star=\rho_G\). An
advantage-weighted (AWR/IQL-style) actor maximizes
\(\mathbb E_{d_G\mu_G}[e^{A^\star/\tau_A}\log\pi_\theta(a\mid s)]\), so the ideal
policy-improvement update is an expectation against
\begin{equation}
 \rho_\pi^\star(s,a)
 =
 Z_A^{-1}d_G(s)\mu_G(a\mid s)
 \exp(A^\star(s,a)/\tau_A),
 \label{eq:actor_target_distribution}
\end{equation}
where \(d_G\) is the state marginal of \(\rho_G\) and
\(\mu_G(a\mid s)=\rho_G(s,a)/d_G(s)\) the federation behavior mixture,
\(A^\star\) is the population advantage, \(\tau_A>0\), and \(Z_A\) normalizes
the density. The analysis needs only that each ideal module update can be
written as \(\Delta_m^\star=\mathbb E_{\rho_m^\star}[g_m]\); the extraction
rules covered by this form are detailed in App.~C1.

\subsection{Intrinsic client errors}
Fix one communication round and its training protocol. Let
\(\widehat\Delta^{\mathrm{loc}}_{m,k}=(\theta_m^0-\theta_{m,k}^{E_k})/(\eta_kE_k)\)
be client \(k\)'s normalized local update for module \(m\in\{Q,\pi\}\) after
\(E_k\) local steps of size \(\eta_k\) from the common round-start
\(\theta_m^0\) (App.~B1); expectations integrate over the client's round data
and optimizer randomness at fixed \(\theta_m^0\). Define
\begin{equation}
 \xi_{m,k}
 =
 \widehat\Delta^{\mathrm{loc}}_{m,k}-\Delta_m^\star,
 \qquad
 h_{m,k}
 =
 \mathbb E\|\xi_{m,k}\|^2 ,
 \label{eq:module_error}
\end{equation}
and the full second-moment matrix
\begin{equation}
 (H_m)_{ij}
 =
 \mathbb E\langle\xi_{m,i},\xi_{m,j}\rangle,
 \qquad
 R_m^{\mathrm{full}}(w)
 =
 w^\top H_mw .
 \label{eq:full_module_risk_main}
\end{equation}
The vector \(h_m=\diag(H_m)\) is the intrinsic client value for module \(m\):
smaller \(h_{m,k}\) means greater value. It is defined by the realized update
error, before any certificate is chosen.

\begin{definition}[Mean-orthogonal FORL instances]
\label{def:instance_class}
Let \(\mathcal F\) contain the FORL instances satisfying
\(\mathbb E\langle\xi_{m,i},\xi_{m,j}\rangle=0\) for every \(i\neq j\) and
module \(m\), with \(h_{m,k}>0\). Then
\(H_m=\diag(h_m)\) and
\[
 R_m^{\mathrm{full}}(w)=\sum_{k=1}^K w_k^2h_{m,k}.
\]
\end{definition}
For independent client datasets, mean orthogonality holds automatically when
local updates are unbiased and, more generally, whenever the client bias
vectors are pairwise orthogonal. Independence of client samples alone is
insufficient because deterministic biases may remain aligned.

For any instance \(F\), define
\[
\begin{aligned}
 V_{\mathrm{dec},m}(F)&:=\min_{w\in\simplex}R_m^{\mathrm{full}}(w),\\
 V_{\mathrm{dec}}(F)&:=\sum_mV_{\mathrm{dec},m}(F),\\
 V_{\mathrm{sh}}(F)&:=\min_{w\in\simplex}\sum_mR_m^{\mathrm{full}}(w).
\end{aligned}
\]
and \(\Gamma(F):=V_{\mathrm{sh}}(F)-V_{\mathrm{dec}}(F)\). We suppress \(F\)
when the instance is clear.

\section{Structural Theory of Actor--Critic Aggregation}
\label{sec:decoupled_theory}

\subsection{Ranking reversal}

\begin{theorem}[No universal client value]
\label{thm:no_universal}
Fix \(e\in(0,\tfrac13)\). On \(\mathcal X=\{x_1,x_2,x_3\}\) take two clients
with occupancies
\begin{equation}
 \rho_1=(1-e-e^2,\;e,\;e^2),
 \qquad
 \rho_2=(e^2,\;1-e-e^2,\;e),
 \label{eq:witness_rho}
\end{equation}
uniform federation weights \(\alpha=(\tfrac12,\tfrac12)\), for which
\(\rho_Q^\star=\rho_G=\tfrac12(\rho_1+\rho_2)\) holds by construction, and
the high-advantage actor target
\(\rho_\pi^\star=(e^2,e^2,1-2e^2)\), a legal advantage tilt realized by the
one-state, three-action, one-step MDP constructed in App.~F1. Give both clients
the same sample size \(N\), local controls \((\eta,E)\), and per-sample noise,
and let them use the target-reweighted estimator of App.~E1 with denominator
regularizer \(\varepsilon\downarrow0\).
Then the instance lies in \(\mathcal F\),
\begin{equation}
 h_Q\propto\big(1,\;e^{-1}\big),
 \qquad
 h_\pi\propto\big(e^{-1},\;1\big),
 \label{eq:witness_h}
\end{equation}
both up to factors \(1+O(e)\), and the relative price of sharing satisfies
\begin{equation}
 \frac{\Gamma}{V_{\mathrm{dec}}}
 =
 \frac{4}{25\,e}+O(1)
 \xrightarrow[e\downarrow0]{}\infty .
 \label{eq:witness_price}
\end{equation}
Thus no target-independent client ordering is optimal for both modules.
\end{theorem}

Only target-relative coverage differs: client~\(1\) better covers the Bellman
target and client~\(2\) uniquely covers the high-advantage atom \(x_3\), so the
two module optima approach opposite simplex vertices; at \(e=10^{-3}\) every
shared weight leaves at least one module \(250\times\) above its optimum
(App.~F1).

\subsection{Geometry and price of sharing}
\label{subsec:intrinsic}
\label{subsec:criterion}

The sum-risk price below fixes a relative module normalization, which is not
canonical across actor and critic, so Section~\ref{subsec:minimax} also states
the separation in a scale-invariant form; the criterion \(h_Q\propto h_\pi\) is
projective and unaffected. For \(F\in\mathcal F\),
write \(u_k=h_{Q,k}^{-1}\), \(v_k=h_{\pi,k}^{-1}\),
\(U=\sum_ku_k\), and \(V=\sum_kv_k\).

\begin{theorem}[Intrinsic shared optimality and price]
\label{thm:intrinsic_price}
For \(F\in\mathcal F\), the shared and decoupled optima defined above satisfy
\[
 w_{m,k}^\star
 =
 \frac{h_{m,k}^{-1}}{\sum_jh_{m,j}^{-1}},
 \qquad
 w_Q^\star=w_\pi^\star
 \iff
 h_Q\propto h_\pi,
\]
\(V_{\mathrm{dec}}=U^{-1}+V^{-1}\), and
\begin{equation}
 \frac{\Gamma}{V_{\mathrm{dec}}}
 =
 \frac{UV}
 {(U+V)\sum_k\frac{u_kv_k}{u_k+v_k}}
 -1 ,
 \label{eq:milne}
\end{equation}
the relative defect in Milne's inequality. It is nonnegative and vanishes
exactly when \(h_Q\propto h_\pi\).
\end{theorem}

Equation~\eqref{eq:milne} is exactly the defect in Milne's inequality, whose
equality condition is \(h_Q\propto h_\pi\): proportional profiles are precisely
the case in which one vector serves both modules without loss. Local expansions
and extremal examples are in App.~G1.

\subsection{Transcript identifiability}
\label{subsec:observability}

The remaining question is whether the server can recover the target-relative
client geometry without knowing \(\Delta_m^\star\). Each difference
\(\widehat\Delta^{\mathrm{loc}}_{m,i}-\widehat\Delta^{\mathrm{loc}}_{m,j}
=\xi_{m,i}-\xi_{m,j}\) cancels \(\Delta_m^\star\) and has second moment
\((H_m)_{ii}+(H_m)_{jj}-2(H_m)_{ij}\). With
\(P=I-\mathbf1\mathbf1^\top\!/K\), these \emph{population second moments}
determine exactly, by double centering, the centered matrix \(S_m=PH_mP\) and
nothing more of \(H_m\).

\begin{theorem}[Population recovery under mean orthogonality]
\label{thm:observability}
On \(\mathcal F\) with \(K\geq3\), the intrinsic \(h_m\) is recovered
\emph{exactly} from the leave-one-out discrepancies
\(D^{\mathrm{loo}}_{m,k}=\mathbb E\|\widehat\Delta^{\mathrm{loc}}_{m,k}
-\bar\Delta_{m,-k}\|^2\), where
\(\bar\Delta_{m,-k}=(K-1)^{-1}\sum_{j\ne k}
\widehat\Delta^{\mathrm{loc}}_{m,j}\) and \(\Delta_m^\star\) cancels, by the linear
inversion \(h_{m,k}=(D^{\mathrm{loo}}_{m,k}-d\,\Sigma^{\mathrm{loo}}_m)/c\)
with \(c=1-(K-1)^{-2}\), \(d=(K-1)^{-2}\) and
\(\Sigma^{\mathrm{loo}}_m=\tfrac{K-1}{K}\sum_kD^{\mathrm{loo}}_{m,k}\).
Without mean orthogonality, exact recovery from \(S_m\) fails already for
\(K=2\): there are \(H\neq\widetilde H\) with the same \(S_m\), opposite
simplex optima, and an unbounded cross-substitution risk ratio (App.~G1).
\end{theorem}

Thus on \(\mathcal F\) the server recovers the intrinsic geometry without
\(\Delta_m^\star\), so the gap of Theorems~\ref{thm:no_universal}
and~\ref{thm:intrinsic_price} comes from the one-vector constraint, not from
hidden information; outside \(\mathcal F\) only the centered geometry is
identified (App.~G1). Both recovery routes rest on the following fact.

\begin{lemma}[Projective perturbation of inverse-risk weights]
\label{lem:projective}
For \(a\in\mathbb R^K_{>0}\) let \(w(a)\) minimize \(\sum_kw_k^2a_k\) over
\(\simplex\), so \(w_k(a)=a_k^{-1}/\sum_ja_j^{-1}\). For
\(\widehat a\in\mathbb R^K_{>0}\) put \(t_k=a_k/\widehat a_k\),
\(\bar t=\sum_kw_k(a)t_k\), and
\(d_{\mathrm{rel}}(\widehat a,a)
=\log\big(\max_k t_k/\min_k t_k\big)\). Then
\emph{(i)} exactly
\begin{equation}
 w_k(\widehat a)-w_k(a)=w_k(a)\,\frac{t_k-\bar t}{\bar t},
 \label{eq:proj_identity}
\end{equation}
so \(w(\widehat a)=w(a)\) iff \(\widehat a\propto a\): only the relative
geometry of \(\widehat a\) matters, and a uniformly wrong \(\widehat a\)
is harmless;
\emph{(ii)} \(\|w(\widehat a)-w(a)\|_1\leq
e^{\,d_{\mathrm{rel}}(\widehat a,a)}-1\);
\emph{(iii)} if \(\|\widehat a-a\|_\infty\leq\epsilon<a_{\min}:=\min_ka_k\),
then
\begin{equation}
 d_{\mathrm{rel}}(\widehat a,a)
 \;\leq\;\log\frac{1+\epsilon/a_{\min}}{1-\epsilon/a_{\min}}
 \;\leq\;\frac{2\epsilon}{a_{\min}-\epsilon};
 \label{eq:proj_absolute}
\end{equation}
\emph{(iv)} \(d_{\mathrm{rel}}\) is a pseudometric on \(\mathbb R^K_{>0}\)
modulo positive scaling, so error sources compose additively:
\(d_{\mathrm{rel}}(\widehat a,a)\leq d_{\mathrm{rel}}(\widehat a,b)
+d_{\mathrm{rel}}(b,a)\).
\end{lemma}

Since \(d_{\mathrm{rel}}\) is scale-invariant and vanishes exactly on positive
rays, \emph{(iv)} composes estimation and modelling errors on the quotient by
positive scaling, and \eqref{eq:proj_absolute} is where the conditioning
\(a_{\max}/a_{\min}\) enters the bounds below.

\subsection{Oracle and finite-sample separation}
\label{subsec:minimax}

On a family specified independently of the desired lower bound, the
shared-weight restriction incurs scale-invariant regret \(\Omega(1/e)\). This
independent specification is essential:
defining a ``hard class'' by the very conclusion to be proved would be
circular. Let \(\mathcal F_e\) consist of the three-client, four-atom instances
\begin{equation}
 \begin{aligned}
 \rho_1&=(1-2e-e^2,\,e,\,e,\,e^2),\\
 \rho_2&=(e^2,\,1-2e-e^2,\,e,\,e),\\
 \rho_3&=(e,\,e^2,\,1-2e-e^2,\,e),
 \end{aligned}
 \label{eq:family_e}
\end{equation}
with uniform \(\alpha\), \(\rho_Q^\star=\rho_G\),
\(\rho_\pi^\star=(e^2,e^2,e^2,1-3e^2)\), \emph{together with all relabelings
of the clients}. Members share sample sizes, local optimization protocol,
noise model, federation weights, and the form of the public target
specification. They differ in their trajectory laws and therefore in the
distribution of their communicated updates, which is what the server observes.

To make the separation independent of arbitrary actor and critic parameter
scales, we measure the regret of a shared vector relative to each module's own
optimum:
\begin{equation}
 \mathrm{Price}(F)
 \;:=\;\inf_{w\in\simplex}\max_{m\in\{Q,\pi\}}
 \frac{R_m^{\mathrm{full}}(w)}{V_{\mathrm{dec},m}(F)} .
 \label{eq:price}
\end{equation}
The decoupled oracle \(w_m^\star\) attains relative risk \(1\) for each
module, and \eqref{eq:price} is unchanged by \(h_m\mapsto c_mh_m\) for
arbitrary \(c_Q,c_\pi>0\): no cross-module normalization is assumed. By the
mediant inequality it also dominates
\(V_{\mathrm{sh}}(\lambda)/V_{\mathrm{dec}}(\lambda)\) for every
\(\lambda=(\lambda_Q,\lambda_\pi)>0\), where
\(V_{\mathrm{sh}}(\lambda):=\min_w\sum_m\lambda_mR_m^{\mathrm{full}}(w)\)
and \(V_{\mathrm{dec}}(\lambda):=\sum_m\lambda_mV_{\mathrm{dec},m}\).
Thus the bound below covers every relative module valuation at once (App.~G1).

\begin{theorem}[Separation of shared and target-relative aggregation]
\label{thm:minimax_separation}
Let \(e\in(0,\tfrac14)\); part \emph{(i)} is proved with the stated constant on
the subinterval \(e\in(0,\tfrac1{10}]\).
\emph{(i) instance-wise shared lower bound, even with full instance knowledge.} For every
\(F\in\mathcal F_e\) and every \(w\in\simplex\), however obtained, including
from full knowledge of \(F\),
\begin{equation}
 \max_m\frac{R_m^{\mathrm{full}}(w)}{V_{\mathrm{dec},m}(F)}
 \;\geq\;
 \mathrm{Price}(F)
 \;\geq\;
 \frac{V_{\mathrm{sh}}(F)}{V_{\mathrm{dec}}(F)}
 \;\geq\;
 \frac{1}{44\,e},
 \label{eq:minimax_lower}
\end{equation}
\emph{(ii) a decoupled procedure using only population transcript moments.}
Let
\(\mathcal A_{\mathrm{dec}}\) form the leave-one-out discrepancies of
Theorem~\ref{thm:observability}, invert them exactly to \(h_m\), and return
\(w_m\propto h_m^{-1}\). Then
\begin{equation}
 \sup_{F\in\mathcal F_e}
 \frac{R_Q^{\mathrm{full}}(w_Q)+R_\pi^{\mathrm{full}}(w_\pi)}
 {V_{\mathrm{dec}}(F)}
 \;=\;1 .
 \label{eq:minimax_upper}
\end{equation}
Hence every shared vector has an \(\Omega(1/e)\) worst-module ratio on this
family, while \(\mathcal A_{\mathrm{dec}}\) attains unit decoupled sum-risk
ratio; the separation diverges as \(e\downarrow0\).
\end{theorem}

The penalty is structural: the lower bound is instance-wise and binds even an
omniscient shared rule, while the upper bound is attained with strictly
\emph{less} information (Theorem~\ref{thm:observability}). Constants,
relabeling closure and the minimax reading are in App.~G1.

\label{subsec:endtoend}
The replicated-transcript protocol below turns the population identifiability
of \eqref{eq:minimax_upper} into finite recovery.

\begin{definition}[Replicated-transcript protocol]
\label{def:replicated}
Fix the common round-start parameters \(\theta^0\). For every client \(k\) and
module \(m\) the server observes
\begin{equation}
 \{\widehat\Delta^{\mathrm{loc}}_{m,k}(r)\}_{r\leq R}
 \;\overset{\mathrm{i.i.d.}}{\sim}\;
 \mathcal L\big(\widehat\Delta^{\mathrm{loc}}_{m,k}\mid\theta^0\big),
 \label{eq:replicated}
\end{equation}
each replicate using the same local protocol and sample size \(N_k\) while
independently resampling the round data \emph{and} the optimizer randomness
that the expectation defining \(h_{m,k}\) in \eqref{eq:module_error}
integrates over. So \(R\) replicates one communication round rather than
indexing further training, consumes \(RN_k\) local samples per client, and
transmits \(R\) update vectors per module. An ordinary round has \(R=1\).
\end{definition}

Repeated optimizer seeds on one fixed dataset do not in general satisfy this
model;
split-sample implementations do, at block size \(N/R\) (App.~G1).

With replicates in this sense, set
\(\bar\Delta_{m,-k}(t)=(K-1)^{-1}\sum_{j\ne k}
\widehat\Delta^{\mathrm{loc}}_{m,j}(t)\) and
\begin{equation}
 \begin{gathered}
 \widehat D^{\mathrm{loo}}_{m,k}
 =\frac1R\sum_{t=1}^R\big\|\widehat\Delta^{\mathrm{loc}}_{m,k}(t)
 -\bar\Delta_{m,-k}(t)\big\|^2,\\[2pt]
 \widehat h_m=\big(\widehat D^{\mathrm{loo}}_m
 -d\,\widehat\Sigma^{\mathrm{loo}}_m\big)/c .
 \end{gathered}
 \label{eq:emp_loo}
\end{equation}

\begin{theorem}[Empirical recovery and finite-sample separation]
\label{thm:endtoend}
Let \(F\in\mathcal F\) with \(K\geq3\) and
\(\|\widehat\Delta^{\mathrm{loc}}_{m,k}\|\leq G\) almost surely for every
\(m,k\). With probability at least \(1-\delta\), simultaneously for both
modules,
\begin{equation}
 \begin{aligned}
 \max_{m\in\{Q,\pi\}}\max_k
 \big|\widehat h_{m,k}-h_{m,k}\big|&\leq\varepsilon_R,\\
 \varepsilon_R&:=
 \frac{K-1}{K-2}\,4G^2\sqrt{\frac{\log(4K/\delta)}{2R}} .
 \end{aligned}
 \label{eq:emp_rate}
\end{equation}
Write \(h_{\min,m}=\min_kh_{m,k}\) and suppose
\begin{equation}
 \varepsilon_R<h_{\min,m}
 \qquad\text{for both modules,}
 \label{eq:positivity}
\end{equation}
which guarantees \(\widehat h_{m,k}>0\) for every \(k\), so that
\(\widehat w_{m,k}\propto\widehat h_{m,k}^{-1}\) is well defined; the affine
inversion \eqref{eq:emp_loo} can otherwise return nonpositive entries at
finite \(R\). Under \eqref{eq:positivity}, Lemma~\ref{lem:projective} at \(a=h_m\),
\(\widehat a=\widehat h_m\), \(\epsilon=\varepsilon_R\) bounds
\(\|\widehat w_m-w_m^\star\|_1\). No calibration term arises because the
estimand is \(h_m\) itself, and the aggregation excess is exactly
\(\|\widehat w_m-w_m^\star\|_{D_m}^2\) with \(D_m=\diag(h_m)\). Writing
\(u_{m,k}=\widehat h_{m,k}/h_{m,k}\) for the coordinatewise relative errors
and \(\mathbb E_{w_m^\star}[f]:=\sum_kw_{m,k}^\star f_k\), with
\(\operatorname{CV}_{w_m^\star}\) denoting the corresponding weighted
coefficient of variation, the excess obeys the exact identity
\begin{equation}
 \frac{R_m^{\mathrm{full}}(\widehat w_m)}{V_{\mathrm{dec},m}}
 \;=\;\frac{\mathbb E_{w_m^\star}\big[u_m^{-2}\big]}
 {\big(\mathbb E_{w_m^\star}\big[u_m^{-1}\big]\big)^2}
 \;=\;1+\operatorname{CV}^2_{w_m^\star}\!\big(u_m^{-1}\big),
 \label{eq:cv_identity}
\end{equation}
so that, with \(\epsilon_m:=\max_k|u_{m,k}-1|\),
\(R_m^{\mathrm{full}}(\widehat w_m)/V_{\mathrm{dec},m}-1\leq
\epsilon_m^2/(1-\epsilon_m^2)\), with equality attainable (App.~G1).
Consequently, on the family \(\mathcal F_e\) of
Theorem~\ref{thm:minimax_separation}, with probability \(1-\delta\),
\begin{equation}
 \begin{gathered}
 \frac{\displaystyle\inf_{w\in\simplex}\sum_mR_m^{\mathrm{full}}(w)}
 {\displaystyle\sum_mR_m^{\mathrm{full}}(\widehat w_m)}
 \;\geq\;
 \frac{1/(44\,e)}{1+\Xi_R}
 \quad\text{on }e\in(0,\tfrac1{10}],\\[3pt]
 \Xi_R:=\frac{\sum_m\|\widehat w_m-w_m^\star\|_{D_m}^2}{V_{\mathrm{dec}}}
 \;\leq\;\frac{\varepsilon_R^2}{h_{\min}^2-\varepsilon_R^2},
 \end{gathered}
 \label{eq:endtoend}
\end{equation}
where \(h_{\min}=\min_mh_{\min,m}\). The module-wise bound also gives the
explicit scale-invariant counterpart
\begin{equation}
 \frac{\mathrm{Price}(F)}
 {\displaystyle\max_m
 R_m^{\mathrm{full}}(\widehat w_m)/V_{\mathrm{dec},m}}
 \;\geq\;
 \frac{1/(44e)}
 {1+\varepsilon_R^2/(h_{\min}^2-\varepsilon_R^2)} .
 \label{eq:endtoend_scale_free}
\end{equation}
\end{theorem}

The numerator is the best any shared procedure can do, \emph{even an
omniscient one}; the denominator is attained from \(R\) observed transcripts,
with no calibration term. At a fixed instance \(\Xi_R=O(1/R)\), but the
constant is not uniform over \(\mathcal F_e\), so we solve for \(R\) instead.

\begin{corollary}[Replicate complexity of the separation]
\label{cor:replicate}
Fix \(\eta\in(0,1]\) and let \(h_{\min}=\min_m\min_kh_{m,k}\). If
\begin{equation}
 R\;\geq\;R_0(\eta,\delta)
 :=8\Big(\frac{K-1}{K-2}\Big)^{\!2}\frac{1+\eta}{\eta}\,
 \frac{G^4}{h_{\min}^2}\,\log\frac{4K}{\delta},
 \label{eq:R0}
\end{equation}
then with probability at least \(1-\delta\): the inversion is positive
componentwise for both modules, so \eqref{eq:positivity} holds and
\(\widehat w_m\) is defined; the realized decoupled risk satisfies
\(\sum_mR_m^{\mathrm{full}}(\widehat w_m)\leq(1+\eta)V_{\mathrm{dec}}\), and on
\(\mathcal F_e\)
\begin{equation}
 \frac{\displaystyle\inf_{w\in\simplex}\sum_mR_m^{\mathrm{full}}(w)}
 {\displaystyle\sum_mR_m^{\mathrm{full}}(\widehat w_m)}
 \;\geq\;\frac1{44\,(1+\eta)\,e}
 \quad\text{on }e\in(0,\tfrac1{10}].
 \label{eq:replicate_sep}
\end{equation}
\end{corollary}

Accuracy and positivity are the same requirement: \eqref{eq:R0} is exactly
\(\varepsilon_R^2\leq\tfrac{\eta}{1+\eta}h_{\min}^2\), which implies
\eqref{eq:positivity} for \(\eta\leq1\). Since \(h_{m,k}\leq4G^2\) when also
\(\|\Delta_m^\star\|\leq G\), \eqref{eq:R0} forces
\(R_0\gtrsim\operatorname{cond}(h_m)^2\) with
\(\operatorname{cond}(h_m)=h_{\max,m}/h_{\min,m}\), which is \(\Theta(1/e^2)\)
on \(\mathcal F_e\): the separation grows as \(1/e\) while the sufficient
budget grows as \(1/e^2\); constants and measured scalings are in App.~G1.
\(R\) counts transcript replicates, not offline samples \(N_k\), and off
\(\mathcal F\) the certificate route of Section~\ref{sec:error_bounds} is what
remains.

\subsection{Beyond mean orthogonality}
\label{subsec:transfer}

\begin{proposition}[Robustness to correlated client errors]
\label{thm:full_shared_validity}
\label{thm:transfer}
Assume \(H_m\succ0\), let \(D_m=\diag(h_m)\),
\(w_m^{\mathrm{diag}}=\argmin_{\simplex}w^\top D_mw\),
\(w_m^{\mathrm{full}}=\argmin_{\simplex}w^\top H_mw\), and
\[
\kappa_m=
\frac{\lambda_{\max}(D_m^{-1/2}H_mD_m^{-1/2})}
{\lambda_{\min}(D_m^{-1/2}H_mD_m^{-1/2})}.
\]
Then
\begin{equation}
 R_m^{\mathrm{full}}(w_m^{\mathrm{diag}})
 \;\leq\;\kappa_m\,R_m^{\mathrm{full}}(w_m^{\mathrm{full}}) .
 \label{eq:transfer}
\end{equation}
\end{proposition}

So the diagonal target-relative rule stays faithful whenever cross-client
correlation is relatively well conditioned, with \(\kappa_m=1\) on
\(\mathcal F\). With independent client noise only the biases
\(b_{m,k}=\mathbb E\xi_{m,k}\) enter the cross terms; then
\(D_m^{-1/2}H_mD_m^{-1/2}=I-\diag(\beta)+\tilde G\) with \(\tilde G\succeq0\),
\(\operatorname{tr}\tilde G=\sum_k\beta_k\) and
\(\beta_k=\|b_{m,k}\|^2/h_{m,k}<1\), so
\(\kappa_m\leq(1+\sum_k\beta_k)/(1-\max_k\beta_k)\): near 1 when noise
dominates bias, and large only when sizable biases are shared by a client
subset, e.g.\ clients logged by one behavior policy. In our D4RL runs
\(\kappa_m\in[1.7,2.8]\) and the diagonal rule is within \(3\%\) of the
full-risk optimum (App.~L1.4). When both constrained minimizers are interior, the rule is
exact far beyond the ray \(H_m\propto D_m\): with \(M=D_m\) and
\(E=H_m-D_m\),
\(\argmin_{\simplex}w^\top(M+E)w=\argmin_{\simplex}w^\top Mw\) exactly when
\(EM^{-1}\mathbf1\in\mathrm{span}(\mathbf1)\), a subspace of codimension
\(K-1\). KKT boundary cases, a complementary residual bound and the sharpness of both
constants are in App.~G1.

\section{Trajectory Certificates under Ordinary Local SGD}
\label{sec:error_bounds}

Trajectory certificates extend target-relative weighting to ordinary local
SGD without replicated transcripts: built from each client's own trajectory
statistics, they give upper envelopes \(\mathcal B_{m,k}\) of \(h_{m,k}\), and
inverse-certificate weighting recovers the inverse-\(h\) geometry when
\(h_{m,k}/\mathcal B_{m,k}\) varies little across clients. For
\(m\in\{Q,\pi\}\) define the target mismatch
\(D_k^m=W_1(\rho_k,\rho_m^\star)+\mathbf1\{m=\pi\}\zeta_Q\), with \(W_1\) the
\(1\)-Wasserstein distance and \(\zeta_Q\) a bound on the critic-induced
perturbation of the actor target.

\begin{proposition}[Trajectory certificate and projective weighting]
\label{prop:plain_profile}
\label{thm:calibration}
Under the boundedness, Lipschitz, stochastic-moment and local-step stability
conditions of App.~D1, the normalized update of ordinary local SGD satisfies
\begin{equation}
 \begin{split}
 h_{m,k}\leq\mathcal B^{\mathrm{pl}}_{m,k}:={}&
 3C_b(b^{\mathrm{pl}}_{m,k})^2+3\frac{V^{\mathrm{pl}}_{m,k}}{N_k}\\
 &+3c_d(\eta_kE_k)^2(b^{\mathrm{pl}}_{m,k}+\nu_m)^2,
 \end{split}
 \label{eq:plain_profile}
\end{equation}
with \(b^{\mathrm{pl}}_{m,k}=\beta_{m,k}+L_z^mD_k^m\), where \(\beta_{m,k}\)
bounds the module field gap, \(L_z^m\) is the sample-space Lipschitz constant,
\(V^{\mathrm{pl}}_{m,k}\) the stochastic factor, \((\eta_k,E_k)\) the local
step and epoch controls, \(\nu_m\) a client-independent round-start scale, and
\(C_b,c_d\) client-independent constants, all fixed in App.~D1. Moreover, for
any
positive certificate \(\mathcal B_m\), inverse-certificate weighting
\(w_{m,k}(\mathcal B_m)\propto\mathcal B_{m,k}^{-1}\) obeys
\begin{equation}
 \|w_m(\mathcal B_m)-w_m^\star\|_1
 \leq e^{\,d_{\mathrm{rel}}(\mathcal B_m,h_m)}-1,
 \label{eq:cert_weight}
\end{equation}
where \(d_{\mathrm{rel}}(\mathcal B_m,h_m)
=\log(\max_k t_{m,k}/\min_k t_{m,k})\) and
\(t_{m,k}=h_{m,k}/\mathcal B_{m,k}\).
\end{proposition}

The three terms of \eqref{eq:plain_profile} capture target and field mismatch,
finite-sample stochasticity, and local drift. By Lemma~\ref{lem:projective},
inverse-certificate weighting depends only on \emph{relative} tightness: a
certificate loose by orders of magnitude still selects the intrinsic weights
when its looseness is client-independent.

For a plug-in \(\widehat{\mathcal B}_m\),
Lemma~\ref{lem:projective}\emph{(iv)} separates the projective error into a
part that vanishes with data and a part that does not,
\begin{equation}
 d_{\mathrm{rel}}(\widehat{\mathcal B}_m,h_m)\leq
 \underbrace{d_{\mathrm{rel}}(\widehat{\mathcal B}_m,\mathcal B_m)}_{
 \textstyle\eps_N,\ \text{estimation}}
 +\underbrace{d_{\mathrm{rel}}(\mathcal B_m,h_m)}_{
 \textstyle\tau_m,\ \text{calibration}},
 \label{eq:two_sources}
\end{equation}
Hence \(\|\widehat w_m-w_m^\star\|_1\leq e^{\eps_N+\tau_m}-1\). When the
intrinsic optimum is interior and the risk is diagonal,
\begin{equation}
 R_m^{\mathrm{full}}(\widehat w_m)-R_m^{\mathrm{full}}(w_m^\star)
 \leq h_{\max,m}\big(e^{\eps_N+\tau_m}-1\big)^2 .
 \label{eq:cert_excess}
\end{equation}
Projective calibration is thus the interface between trajectory statistics and
intrinsic client weighting. Only \(\eps_N\) vanishes with data: \(\tau_m\) is
a property of the certificate, zero exactly when its inflation is
client-independent, and it is the term Theorem~\ref{thm:endtoend} does not
pay. The one-sided bound \eqref{eq:plain_profile} does not by itself make
\(\tau_m\) small: small \(\tau_m\) is an assumption (term-wise calibration,
App.~I1.2), not a consequence of the FORL conditions, and
Section~\ref{subsec:calibration} measures it. The two routes instead use \(R\) replicated transcripts and a client's own
\(N_k\) samples, respectively. Finite-tabular rates, calibration conditions, pairwise misranking diagnostics
and implementation details are in App.~I1. In the evaluation the server uses the plug-in rule
\(w_{m,k}\propto\widehat{\mathcal B}_{m,k}^{-1}\).
Algorithm~\ref{alg:decoupled} summarizes one round: relative to FedAvg it only
replaces one client-weight vector by two, and inference is unchanged. Floors
and smoothing (App.~I1.3) are optional stabilizers outside the guarantees.

\begin{algorithm}[t]
\caption{One round of target-relative (decoupled) aggregation}
\label{alg:decoupled}
\begin{algorithmic}[1]
\REQUIRE round-start \(\theta_Q^0,\theta_\pi^0\); server step \(\eta_{\mathrm s}\)
\STATE each client \(k\) sends \(\widehat\Delta^{\mathrm{loc}}_{Q,k}\),
\(\widehat\Delta^{\mathrm{loc}}_{\pi,k}\) (route (a): \(R\) replicates;
route (b): its certificate statistics)
\FOR{each module \(m\in\{Q,\pi\}\)}
\STATE (a) \(\widehat h_{m,k}\) by leave-one-out inversion \eqref{eq:emp_loo}
(Thms.~\ref{thm:observability},~\ref{thm:endtoend}), or (b) the plug-in
certificate \(\widehat{\mathcal B}_{m,k}\) (Prop.~\ref{thm:calibration})
\STATE \(w_{m,k}\propto\widehat h_{m,k}^{-1}\) (resp.\
\(\widehat{\mathcal B}_{m,k}^{-1}\)), normalized on \(\Delta_K\)
\STATE \(\theta_m^0\leftarrow\theta_m^0-\eta_{\mathrm s}\sum_kw_{m,k}
\widehat\Delta^{\mathrm{loc}}_{m,k}\)
\ENDFOR
\end{algorithmic}
\end{algorithm}

\begin{figure*}[!t]
\centering
\includegraphics[width=\textwidth]{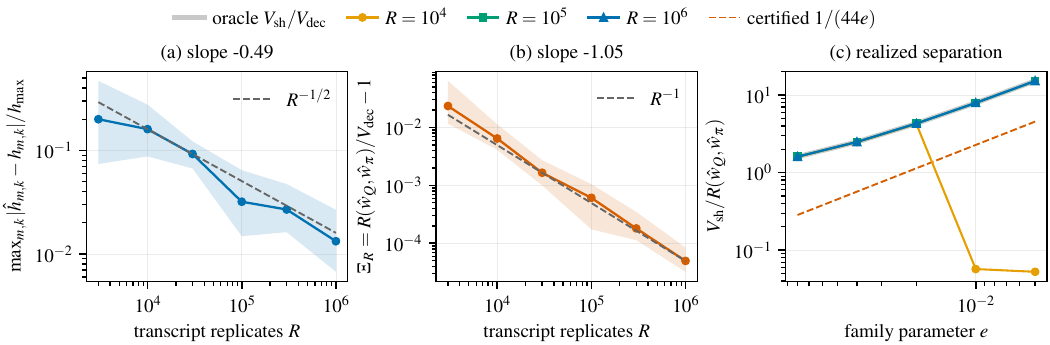}
\caption{Finite-replicate recovery on \(\mathcal F_e\), simulated from the
family's actual transcript law under Definition~\ref{def:replicated} with the
inversion reported unclipped. (a)~Empirical profile error follows the
\(R^{-1/2}\) rate of Theorem~\ref{thm:endtoend}. (b)~Excess aggregation risk
follows the predicted \(R^{-1}\). (c)~With \(e\) decreasing left to right, the realized
separation emerges once \(R\) reaches the \(\operatorname{cond}(h)^2\) scale
that Corollary~\ref{cor:replicate} names, and thereafter tracks the oracle
\(\Theta(1/e)\); the dashed line is the certified floor \(1/(44e)\). Curves show medians, bands interquartile ranges
over seeds; full settings in App.~G1.}
\label{fig:replicate}
\end{figure*}

\begin{figure}[!t]
\centering
\includegraphics[width=\columnwidth]{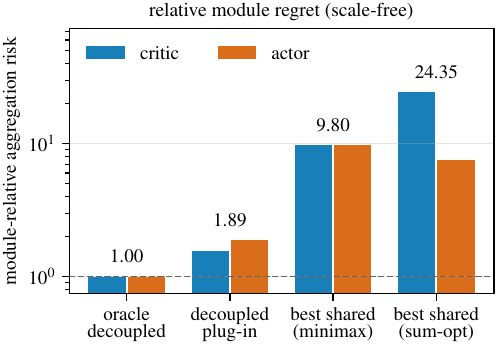}
\caption{Relative module regret
\(R_m^{\mathrm{full}}(w)/V_{\mathrm{dec},m}\) under ordinary local SGD,
invariant to any cross-module rescaling; lower is better, \(1\) is the
decoupled optimum. Numbers give \(\max_m\).}
\label{fig:calibration}
\end{figure}

\section{Evaluation}
\label{sec:experiments}

We test the two finite-data predictions that operationalize the structural
theory: \(R^{-1/2}\) profile recovery with \(R^{-1}\) excess risk, and
certificate-based target-relative weighting under ordinary local SGD.

\subsection{Finite-replicate separation}
\label{subsec:replicate_eval}

Figure~\ref{fig:replicate} evaluates Theorem~\ref{thm:endtoend} directly on
the transcript law of \(\mathcal F_e\), using importance-weighted Rademacher
local updates under Definition~\ref{def:replicated} rather than a Gaussian
surrogate. The simulated instance therefore lies provably in \(\mathcal F\),
and \(h_{m,k}\) is known in closed form. The empirical profile error scales as \(R^{-0.49}\),
matching the predicted \(R^{-1/2}\), while the excess aggregation risk scales
as \(R^{-1.05}\), matching the \(R^{-1}\) consequence of the exact
coefficient-of-variation identity \eqref{eq:cv_identity}: the excess is
quadratic in the relative error, so the weights are far more robust than the
profile they are built from. The separation emerges once the replicate budget reaches
the conditioning scale \(\operatorname{cond}(h)^2\) predicted by
Corollary~\ref{cor:replicate}, after which the realized curve tracks the
oracle \(\Theta(1/e)\) and stays above the certified \(1/(44e)\) throughout
the sweep. Thus the separation is not an artifact of population moments, and
the budget at which it appears is the one the theory names. Operating points,
positivity frequencies and seed-wise statistics are in App.~G1.

\subsection{Certificate weighting under ordinary local SGD}
\label{subsec:calibration}

Under ordinary local SGD with \(K=8\) clients, each plug-in certificate is
estimated from that client's own \(N_k=200\) samples while \(h_{m,k}\) is
measured through \(400\) independent protocol replays for evaluation. Across
the eight clients, the Spearman correlation between plug-in certificate values
and measured errors is \(0.976\) for the critic and \(1.000\) for the actor.
Ranks alone do not control \eqref{eq:cert_weight}: the projective distortion
it requires is \(d_{\mathrm{rel}}(\widehat{\mathcal B}_m,h_m)=1.19\) (critic)
and \(0.98\) (actor), and the analytic upper-bound certificate, two orders of
magnitude looser in absolute terms, has \(1.07\) and \(0.87\)
(App.~I1.3, K1.4).

Using only client-local trajectory statistics, the certificate-based
decoupled rule attains worst-module regret \(1.89\) against \(9.80\) for the
oracle-best shared vector, a \(5.2\times\) reduction in the run of
Figure~\ref{fig:calibration}. Over \(20\) further seeds the medians [IQR] are
\(2.4\) [\(2.1,3.2\)] against \(9.8\) [\(9.7,10.1\)] for the best shared
vector (numerical minimax), below it in \(20/20\) seeds (App.~L1.5); FedAvg reaches
\(14.4\), quality-weighted sharing \(21.6\), and heuristic module splits
(critic by size, actor by data quality; inverse target mismatch) \(9.4\) and
\(5.6\); all ratios use the scale-invariant \eqref{eq:price}. The gain holds well
beyond the mean-orthogonal class: here \(\kappa_m\approx60/808\) (critic/actor;
20-seed medians) and
off-diagonal entries carry \(67\%/90\%\) of \(\|H_m\|_F\), yet the diagonal
inverse-\(h\) rule loses only \(1.28\times/2.95\times\) against the full-risk
optimum, so certificate weighting is not confined to the exact inversion
regime. The remaining shared-rule gap comes from the one-vector constraint,
not estimator quality; the vector minimizing \(R_Q+R_\pi\) holds its actor
regret at \(7.59\) only by letting the critic's reach \(24.35\). Scatters,
ranking diagnostics and matched D4RL comparisons over three MuJoCo tasks and
four FORL families are in App.~I1 and~L1.

\section{Conclusion}
\label{sec:conclusion}

Client value in federated offline actor--critic aggregation is
target-relative: actor and critic rankings can reverse even under matched
client controls. On an explicit matched-control family, even an oracle shared
vector incurs an \(\Omega(1/e)\) worst-module structural cost relative to
module-specific aggregation. Under mean orthogonality, replicated transcripts
recover module-specific weights with finite-sample guarantees; calibrated
trajectory certificates extend target-relative weighting to ordinary local
SGD. Together, these results establish target-relative weighting as
structurally necessary on hard instances and accessible through complementary
transcript and certificate routes. Extending the separation from one-round
aggregation risk to multi-round policy return, under contraction and
target-drift control, is the main open step.

\bibliography{references}

\clearpage
\appendix
\renewcommand{\thesection}{\Alph{section}1}
\numberwithin{equation}{section}
\setcounter{figure}{0}
\setcounter{table}{0}
\renewcommand{\thetable}{S\arabic{table}}
\renewcommand{\thefigure}{S\arabic{figure}}
\setcounter{definition}{0}\renewcommand{\thedefinition}{S\arabic{definition}}
\setcounter{proposition}{0}\renewcommand{\theproposition}{S\arabic{proposition}}
\setcounter{theorem}{0}\renewcommand{\thetheorem}{S\arabic{theorem}}
\setcounter{lemma}{0}\renewcommand{\thelemma}{S\arabic{lemma}}
\setcounter{corollary}{0}\renewcommand{\thecorollary}{S\arabic{corollary}}
\setcounter{remark}{0}\renewcommand{\theremark}{S\arabic{remark}}
\setcounter{assumption}{0}\renewcommand{\theassumption}{S\arabic{assumption}}
\setcounter{claim}{0}\renewcommand{\theclaim}{S\arabic{claim}}
\emergencystretch=3em
\begin{center}{\Large\bf Technical Appendices}\end{center}

\section{Reading Guide}
\label{app:guide}

These appendices keep the intrinsic-first proof chain. Apps.~B1--E1 give
notation, actor scope, assumptions, and the reweighted analogue; App.~F1
proves the witness. App.~G1 follows the order of Section~4 of the main text:
the projective perturbation lemma, the sharing price and ratio dispersion,
what update differences identify, the oracle separation, the finite-\(R\)
finite-sample separation with its replicate complexity, and the full-risk
transfer; each subsection also carries the commentary the compressed
Section~4 defers.
App.~H1 proves the ordinary local-SGD certificate. App.~I1 carries everything
the compressed Section~5 defers: inverse-certificate weighting, which
heterogeneity separates the modules, the term-wise calibration condition and
why it is assumed rather than derived, finite-sample certificate recovery and
its tabular rate, the pairwise misranking criterion, and the practical
flooring and smoothing rules. Apps.~J1--L1 give
the controlled construction, parameter sweeps, and complete numerical
record. Throughout, \(\mathcal B_{m,k}\) certifies the intrinsic
\(h_{m,k}\); it does not define client value.

\begin{table*}[!t]
\centering
\small
\setlength{\tabcolsep}{4pt}
\renewcommand{\arraystretch}{1.08}
\begin{tabularx}{0.98\textwidth}{@{}p{0.15\textwidth}p{0.19\textwidth}p{0.22\textwidth}X@{}}
\toprule
Result & Structural setting & Information available & Conclusion \\
\midrule
Thm.~\ref{thm:no_universal} &
Exact FORL witness &
Oracle module targets and profiles &
Actor and critic rankings reverse; the relative sharing price diverges.\\
Thm.~\ref{thm:intrinsic_price} &
Mean-orthogonal \(H_m=D_m\) &
Intrinsic \(h_Q,h_\pi\) &
One shared optimum exists iff \(h_Q\propto h_\pi\); the sharing price is exact.\\
Thm.~\ref{thm:observability} &
Mean orthogonality versus general \(H_m\) &
Population moments of update differences &
Exact recovery holds on \(\mathcal F\); outside it, only \(PH_mP\) is identified.\\
Thm.~\ref{thm:minimax_separation} &
Relabeling-closed hard family &
Oracle shared rule versus transcript-adaptive decoupling &
The scale-invariant separation is \(\Omega(1/e)\).\\
Thm.~\ref{thm:endtoend} &
\(\mathcal F\) with replicated transcripts &
Finite empirical discrepancy moments &
Intrinsic profiles converge at \(R^{-1/2}\) and excess risk at \(R^{-1}\).\\
Prop.~\ref{thm:transfer} &
General positive-definite \(H_m\) &
\(h_m\) plus cross-client second moments &
Conditioned transfer controls the diagonal rule; some correlation directions are invisible.\\
Prop.~\ref{prop:plain_profile} &
Ordinary local SGD &
Each client's trajectory statistics &
A client-local upper proxy is deployable; its weighting accuracy is projective.\\
\bottomrule
\end{tabularx}
\caption{Theory map: structural setting, information, and claim of each main result.}
\label{tab:theory_map}
\end{table*}

\section{Notation and One-Round Protocol}
\label{app:notation}

\begin{table*}[!t]
\centering
\small
\setlength{\tabcolsep}{5pt}
\renewcommand{\arraystretch}{1.08}
\begin{tabularx}{0.97\textwidth}{@{}lX@{}}
\toprule
Symbol & Meaning \\
\midrule
\(\mathbb P_k,\rho_k,N_k\) &
Client \(k\)'s trajectory law, discounted state--action occupancy, and
number of independent offline samples.\\
\(\rho_Q^\star,\rho_\pi^\star\) &
Critic Bellman-regression and actor policy-improvement target measures.\\
\(\widehat\Delta^{\mathrm{loc}}_{m,k},\Delta_m^\star\) &
Normalized local update and ideal population update for module
\(m\in\{Q,\pi\}\).\\
\(\xi_{m,k},h_{m,k},H_m\) &
Client update error, its intrinsic second moment, and the full cross-client
second-moment matrix.\\
\(R_m^{\mathrm{full}}(w)\) &
True one-round aggregation risk \(w^\top H_mw\).\\
\(D_m,w_m^{\mathrm{diag}},w_m^{\mathrm{full}}\) &
\(\diag(h_m)\), its simplex minimizer, and the full-risk simplex minimizer.\\
\(\mathcal B^{\mathrm{pl}}_{m,k}\) &
Trajectory certificate for the ordinary, non-reweighted local-SGD update.\\
\(b^{\mathrm{pl}}_{m,k}\) &
Target-relative population field mismatch
\(\beta_{m,k}+L_z^mD_k^m\), where
\(D_k^m=W_1(\rho_k,\rho_m^\star)+\mathbf1\{m=\pi\}\zeta_Q\).\\
\(\chi_h\) &
Weighted dispersion of the ratios \(h_{Q,k}/h_{\pi,k}\).\\
\bottomrule
\end{tabularx}
\caption{Core notation. All aggregation objects are module specific.}
\label{tab:supp_notation}
\end{table*}

For ordinary local SGD, let
\begin{equation}
 \widehat G_{m,k}(\theta)
 =
 \frac1{N_k}\sum_{i=1}^{N_k}g_{m,k}(Z_{k,i};\theta),
 \qquad Z_{k,i}\stackrel{\mathrm{iid}}{\sim}\rho_k,
 \label{eq:supp_empirical_field}
\end{equation}
and perform
\begin{equation}
 \theta_{m,k}^{e+1}
 =
 \theta_{m,k}^{e}-\eta_k\widehat G_{m,k}(\theta_{m,k}^{e}),
 \qquad
 \theta_{m,k}^{0}=\theta_m^0 .
 \label{eq:supp_plain_steps}
\end{equation}
The communicated, normalized endpoint update is
\begin{equation}
 \widehat\Delta^{\mathrm{loc}}_{m,k}
 =
 \frac{\theta_m^0-\theta_{m,k}^{E_k}}{\eta_kE_k}
 =
 \frac1{E_k}\sum_{e=0}^{E_k-1}
 \widehat G_{m,k}(\theta_{m,k}^{e}).
 \label{eq:supp_normalized_update}
\end{equation}
The ideal update is
\(\Delta_m^\star=G_m^\star(\theta_m^0)\), where
\(G_m^\star(\theta)=\mathbb E_{\rho_m^\star}[g_m(Z;\theta)]\).

\newpage

\section{Actor Targets Covered by the Analysis}
\label{app:actor_coverage}

The structural results require only an expectation-form update
\(\Delta_\pi^\star=\mathbb E_{\rho_\pi^\star}[g_\pi]\). The target in
Eq.~\eqref{eq:actor_target_distribution} has this form for the
advantage-weighted extraction used by AWR-, AWAC-, and IQL-style actors.

\begin{proposition}[Advantage-weighted extraction]
\label{app_prop:awr}
Let
\begin{align*}
 J(\theta_\pi)
 &=
 \mathbb E_{(s,a)\sim d_G\mu_G}
 \left[
 e^{A^\star(s,a)/\tau_A}
 \log\pi_{\theta_\pi}(a\mid s)
 \right],\\
 Z_A
 &=
 \mathbb E_{d_G\mu_G}e^{A^\star/\tau_A},\\
 \rho_\pi^\star
 &=
 Z_A^{-1}d_G\mu_Ge^{A^\star/\tau_A},\\
 \nabla_{\theta_\pi}J
 &=
 Z_A\,
 \mathbb E_{\rho_\pi^\star}
 [\nabla_{\theta_\pi}\log\pi_{\theta_\pi}(a\mid s)].
\end{align*}
\end{proposition}

\begin{proof}
Substitute the definition of \(\rho_\pi^\star\) into the expectation and
differentiate under the integral. The scalar \(Z_A\) is independent of the
sample and is absorbed into the update-field scale.
\end{proof}

Behavior-occupancy extraction corresponds to that occupancy as
\(\rho_\pi^\star\). The theory still applies, while conflict can shrink when
the two targets coincide.

\section{Formal Certificate Conditions and Stability Budget}
\label{app:assumptions}

\begin{assumption}[Plain-field regularity]
\label{ass:supp_plain}
For every module and client:
\begin{enumerate}
\setlength{\itemsep}{0pt}
\setlength{\parsep}{0pt}
\setlength{\topsep}{2pt}
 \item \(Z_{k,1},\ldots,Z_{k,N_k}\) are independent draws from \(\rho_k\);
 \item \(\|g_{m,k}(z;\theta)\|\leq G_m\), and
 \(g_{m,k}(z;\cdot)\) is \(L_{\theta,m}\)-Lipschitz on the one-round
 parameter neighborhood;
 \item \(g_m(\cdot;\theta)\) is \(L_z^m\)-Lipschitz in the sample metric;
 \item \(\sup_z\|g_{m,k}(z;\theta)-g_m(z;\theta)\|\leq\beta_{m,k}\);
 \item writing
 \(G_{m,k}^{\mathrm{pl}}(\theta)=\mathbb E_{\rho_k}g_{m,k}(Z;\theta)\),
 the per-sample variance is at most
 \(\sigma_{m,k}^2\), uniformly on the neighborhood;
 \item \(\|G_m^\star(\theta_m^0)\|\leq\nu_m\).
\end{enumerate}
\end{assumption}

\begin{assumption}[Stable local steps]
\label{ass:supp_stability}
For a fixed \(c_{\mathrm{stab}}>0\),
\begin{equation}
 \eta_kL_{\theta,m}E_k\leq c_{\mathrm{stab}}
 \label{eq:supp_stability_budget}
\end{equation}
for all \(m,k\).
\end{assumption}

Repeated epochs over a fixed offline dataset do not increase \(N_k\).
They affect the drift term through \(\eta_kE_k\), while the sampling term
continues to scale as \(N_k^{-1}\).

\begin{lemma}[Frozen-sample local drift]
\label{lem:supp_drift}
Let \(\widehat G\) be \(L\)-Lipschitz and let
\(\theta^{e+1}=\theta^e-\eta\widehat G(\theta^e)\). If
\(\eta LE\leq c_{\mathrm{stab}}\), then
\begin{equation}
 \left\|
 \frac1E\sum_{e=0}^{E-1}\widehat G(\theta^e)
 -\widehat G(\theta^0)
 \right\|
 \leq
 L\eta E e^{c_{\mathrm{stab}}}
 \|\widehat G(\theta^0)\|.
 \label{eq:supp_drift}
\end{equation}
\end{lemma}

\begin{proof}
Let \(d_e=\|\theta^e-\theta^0\|\). Lipschitzness gives
\[
 d_e
 \leq
 \eta\sum_{r<e}
 \big(\|\widehat G(\theta^0)\|+Ld_r\big).
\]
The discrete Gronwall inequality yields
\(
d_e\leq\eta e\,e^{\eta Le}\|\widehat G(\theta^0)\|
\).
Average
\(\|\widehat G(\theta^e)-\widehat G(\theta^0)\|\leq Ld_e\),
use \(e\leq E\), and invoke the stability budget.
\end{proof}

For later bookkeeping define the inflated stochastic factor
\begin{equation}
 V^{\mathrm{pl}}_{m,k}
 =
 \big(1+c_{\mathrm{stab}}^2e^{2c_{\mathrm{stab}}}\big)
 \sigma_{m,k}^2,
 \qquad
 c_d=L_{\theta,m}^2e^{2c_{\mathrm{stab}}}.
 \label{eq:supp_constants}
\end{equation}
This definition absorbs the sampling fluctuation that reappears inside the
drift bound; it does not treat local epochs as fresh samples.

\section{Target-Reweighted Certificate Analogue}
\label{app:reweighted}

The main text studies ordinary local SGD. A target-reweighted analogue applies
when a client has access to a module target and uses the quantities
\begin{equation}
\begin{aligned}
 \widetilde r_{m,k}(z)
 &=
 \frac{\rho_m^\star(z)}{\rho_k(z)+\varepsilon},
 \\
 \bar\varepsilon_{m,k}
 &=
 \int \rho_m^\star(z)
 \frac{\varepsilon}{\rho_k(z)+\varepsilon}\,dz,
 \\
 \Gamma_k^m
 &=
 \left(
 \mathbb E_{\rho_k}\widetilde r_{m,k}^2
 \right)^{-1}.
\end{aligned}
 \label{eq:supp_reweighting_quantities}
\end{equation}

\begin{proposition}[Target-reweighted analogue]
\label{app_prop:reweighted}
Assume the reweighted per-sample field
\(\widetilde r_{m,k}g_{m,k}(\cdot;\theta)\) is
\(L_{\theta,m}^{\mathrm{rw}}\)-Lipschitz in \(\theta\), its variance is at
most \(c_mV_{m,k}/\Gamma_k^m\), and
\(\eta_kL_{\theta,m}^{\mathrm{rw}}E_k\leq c_{\mathrm{stab}}\). Then the
normalized reweighted update satisfies
\begin{equation}
 h_{m,k}^{\mathrm{rw}}
 \leq
 3b_{m,k}^2
 +3\frac{V_{m,k}^{\mathrm{rw}}}{N_k\Gamma_k^m}
 +3c_{d,m}^{\mathrm{rw}}(\eta_kE_k)^2
 (b_{m,k}+\nu_m)^2,
 \label{eq:supp_reweighted_profile}
\end{equation}
where
\[
 b_{m,k}=G_m\bar\varepsilon_{m,k}+\beta_{m,k},
 \quad
 c_{d,m}^{\mathrm{rw}}
 =(L_{\theta,m}^{\mathrm{rw}})^2e^{2c_{\mathrm{stab}}},
\]
and \(V_{m,k}^{\mathrm{rw}}\) includes the same stability inflation as in
Eq.~\eqref{eq:supp_constants}.
\end{proposition}

\begin{proof}
The population mismatch decomposes as
\begin{equation*}
\begin{aligned}
 &\mathbb E_{\rho_k}[\widetilde r_{m,k}g_{m,k}]
 -\mathbb E_{\rho_m^\star}[g_m]\\
 &\quad=
 \mathbb E_{\rho_k}[\widetilde r_{m,k}(g_{m,k}-g_m)]
 -
 \int\rho_m^\star
 \frac{\varepsilon}{\rho_k+\varepsilon}g_m .
\end{aligned}
\end{equation*}
Its norm is at most \(\beta_{m,k}+G_m\bar\varepsilon_{m,k}\), because
\(\mathbb E_{\rho_k}\widetilde r_{m,k}\leq1\). The assumed second moment
gives the sampling term. Lemma~\ref{lem:supp_drift}, applied to the
reweighted frozen-sample map, gives the drift term. The three-term inequality
\(\|a+b+c\|^2\leq3(\|a\|^2+\|b\|^2+\|c\|^2)\) completes the proof.
\end{proof}

The parameter-Lipschitz condition must be imposed on the \emph{reweighted}
field. An unweighted constant does not control a frozen-sample realization:
if \(\rho_k(a)=0.01\), \(\rho_m^\star(a)=0.99\), and
\(\varepsilon=0.01\), a sample at \(a\) multiplies the constant by
\(0.99/0.02=49.5\). Likewise,
\(\mathbb E_{\rho_k}\widetilde r_{m,k}\leq1\) does not bound a realized
ratio. Ratio clipping
\(\widetilde r_{m,k}\leq R_m^{\mathrm{clip}}\) together with an unweighted constant
\(L_{\theta,m}^0\) is one sufficient condition,
\(L_{\theta,m}^{\mathrm{rw}}\leq R_m^{\mathrm{clip}}L_{\theta,m}^0\); this is a
theorem-level sufficient condition, not an algorithmic claim.

\section{Exact Target-Relative Witness}
\label{app:witness}

\begin{proof}[Proof of Theorem~\ref{thm:no_universal}]
Write \(\rho_1=(1-e-e^2,e,e^2)\) and \(\rho_2=(e^2,1-e-e^2,e)\); both are
strictly positive probability vectors for \(e\in(0,\tfrac13)\). With
\(\alpha=(\tfrac12,\tfrac12)\),
\begin{equation}
 \rho_Q^\star=\rho_G=\tfrac12(\rho_1+\rho_2)
 =\Big(\tfrac{1-e}{2},\;\tfrac{1-e^2}{2},\;\tfrac{e(1+e)}{2}\Big),
 \label{eq:supp_witness_rhoG}
\end{equation}
so the critic target is the federation occupancy \emph{by construction}, as
Section~\ref{sec:preliminaries} requires, and no degenerate choice of
\(\alpha\) is involved.

We now realize the actor target by a genuine advantage function. Identify
\(x_i=(s_0,a_i)\) in a one-step MDP with one nonterminal state \(s_0\), three
actions, and a deterministic transition to a terminal state. Let client
\(k\)'s behavior policy satisfy
\(\mu_k(a_i\mid s_0)=\rho_{k,i}\). Then \(d_G(s_0)=1\) and the uniform
federation mixture is \(\mu_G(a_i\mid s_0)=\rho_{G,i}\). Put
\(t_i=\rho_{\pi,i}^\star\) and
\(\ell_i=\log(t_i/\rho_{G,i})\). Both \(t_i\) and \(\rho_{G,i}\) are strictly
positive for \(e\in(0,\tfrac13)\), so every \(\ell_i\) is finite. Define
\[
 \begin{aligned}
 c&=-\sum_{i=1}^3\rho_{G,i}\ell_i,\\
 A^\star(s_0,a_i)&=\tau_A(\ell_i+c),\\
 r(s_0,a_i)&=A^\star(s_0,a_i).
 \end{aligned}
\]
For the population policy \(\pi^\circ=\mu_G\), the one-step construction gives
\[
 \begin{aligned}
 V^{\pi^\circ}(s_0)
 &=\sum_i\rho_{G,i}A^\star(s_0,a_i)=0,\\
 Q^{\pi^\circ}(s_0,a_i)&=r(s_0,a_i),
 \end{aligned}
\]
and hence \(A^{\pi^\circ}=Q^{\pi^\circ}-V^{\pi^\circ}=A^\star\). Moreover,
\[
 \begin{aligned}
 Z_A&=\sum_i\rho_{G,i}e^{A^\star(s_0,a_i)/\tau_A}=e^c,\\
 Z_A^{-1}\rho_{G,i}e^{A^\star(s_0,a_i)/\tau_A}&=t_i.
 \end{aligned}
\]
Thus \(\rho_\pi^\star=(e^2,e^2,1-2e^2)\) is exactly the
advantage-weighted target of a legal MDP, not merely an abstract positive
tilt.

Independently of this reward construction, the reweighted update oracle
attaches to each sample an auxiliary Rademacher optimizer variable \(\sigma\)
with zero mean and unit second moment, and the per-sample field is
\(g(z,\sigma)=\sigma\), identically for both modules and clients, so the ideal
target update is zero. For a target \(t\) and client occupancy \(r\), the
zero-regularization importance-weighted sample has second moment
\[
 \mathbb E_r\Big[\big(\tfrac{t(Z)}{r(Z)}\sigma\big)^2\Big]
 =\sum_{x}\frac{t(x)^2}{r(x)},
\]
and the average of \(N\) independent samples has error second moment
\(N^{-1}\sum_xt(x)^2/r(x)\). All local errors are zero mean and use disjoint
client samples, so cross moments vanish and the instance belongs to
Definition~\ref{def:instance_class}. Sample sizes, local controls, the
conditional noise law and the federation weights are identical across
clients; only occupancy relative to the two targets differs.

Evaluating the four sums with \eqref{eq:supp_witness_rhoG}, and writing
\(\asymp\) for equality up to a factor \(1+O(e)\),
\begin{equation}
 \begin{aligned}
 h_{Q,1}&=\tfrac{(1-e)^2}{4(1-e-e^2)}+\tfrac{(1-e^2)^2}{4e}
 +\tfrac{(1+e)^2}{4}\asymp\tfrac{1}{4e},\\
 h_{Q,2}&=\tfrac{(1-e)^2}{4e^2}+\tfrac{(1-e^2)^2}{4(1-e-e^2)}
 +\tfrac{e(1+e)^2}{4}\asymp\tfrac{1}{4e^2},\\
 h_{\pi,1}&=\tfrac{e^4}{1-e-e^2}+e^3+\tfrac{(1-2e^2)^2}{e^2}
 \asymp\tfrac{1}{e^2},\\
 h_{\pi,2}&=e^2+\tfrac{e^4}{1-e-e^2}+\tfrac{(1-2e^2)^2}{e}
 \asymp\tfrac1e,
 \end{aligned}
 \label{eq:supp_witness_h}
\end{equation}
which is \eqref{eq:witness_h}: the critic prefers client \(1\) by a factor
\(e^{-1}\) and the actor prefers client \(2\) by the same factor. The
mechanism is visible term by term. The critic target places mass
\(\approx\tfrac12\) on \(x_2\), where client \(1\) has \(e\) and client \(2\)
has \(1-e-e^2\); the actor target places mass \(\approx1\) on \(x_3\), where
client \(1\) has \(e^2\) and client \(2\) has \(e\).

For the price, apply \eqref{eq:milne} with \(u=1/h_Q\asymp(4e,4e^2)\) and
\(v=1/h_\pi\asymp(e^2,e)\). Then \(U\asymp4e\), \(V\asymp e\), and
\[
 S=\frac{u_1v_1}{u_1+v_1}+\frac{u_2v_2}{u_2+v_2}
 \asymp\frac{4e^3}{4e}+\frac{4e^3}{e}
 =5e^2 ,
\]
so \(UV/[S(U+V)]\asymp 4e^2/(5e^2\cdot5e)=4/(25e)\) and
\[
 \frac{\Gamma}{V_{\mathrm{dec}}}=\frac{4}{25e}-1+O(1),
\]
which is \eqref{eq:witness_price} and diverges as \(e\downarrow0\).
\end{proof}

At \(e=10^{-3}\) the exact values are
\(h_Q=(250.4998,\,2.4950\times10^5)\),
\(h_\pi=(9.99996\times10^5,\,999.996)\),
\(w_Q^\star=(0.99900,0.00100)\), \(w_\pi^\star=(0.00100,0.99900)\),
\(\Gamma/V_{\mathrm{dec}}=159.3609\) and
\(V_{\mathrm{sh}}/V_{\mathrm{dec}}=160.3609\); the leading-order prediction
\(4/(25e)-1=159\) matches to \(0.2\%\), and the agreement improves to
\(10^{-5}\) by \(e=10^{-6}\).

\begin{remark}[Why the critic target cannot equal a single client's law]
\label{rem:witness_alpha}
The construction does not make each client's occupancy coincide with one
module target. Because
\(\rho_Q^\star=\rho_G=\sum_k\alpha_k\rho_k\), the critic target is always a
convex combination of client occupancies, so it can equal \(\rho_1\) only if
\(\alpha=(1,0)\), which describes a federation whose target ignores client \(2\)
entirely. The actor target carries no such constraint, being an exponential
tilt of \(\rho_G\). Separation must therefore be produced by one client
covering the \emph{mixture} well and another covering the \emph{tilt} well,
which is exactly \eqref{eq:witness_rho}. On a two-point space this is not
enough: two mirror clients with any \(\alpha=(1-\gamma,\gamma)\) give a price
bounded for each fixed \(\gamma>0\) (numerically \(2/3\) at
\(\gamma=\tfrac12\) and \(44.5\) at \(\gamma=0.1\)), diverging only as
\(\gamma\downarrow0\). A third atom, separating ``covers the mixture'' from
``covers the tilt'', is what makes the price unbounded at fixed uniform
\(\alpha\).
\end{remark}

\section{Intrinsic and Full-Risk Aggregation Proofs}
\label{app:aggregation}

\subsection{Projective perturbation of inverse-risk weights}
\label{app:projective}

Lemma~\ref{lem:projective} is the one perturbation fact the paper uses
repeatedly: at an empirical \(\widehat h_m\)
(Theorem~\ref{thm:endtoend}), at a certificate \(\mathcal B_m\)
(Proposition~\ref{thm:calibration}), at estimated certificate components
(App.~I1), and at a split-sample block size
(Definition~\ref{def:replicated}). We prove it once here.

\begin{proof}[Proof of Lemma~\ref{lem:projective}]
\emph{(i).} Strict convexity and Lagrange stationarity give
\(w_k(a)=a_k^{-1}/\sum_ja_j^{-1}\) as the unique minimizer of
\(\sum_kw_k^2a_k\) on \(\simplex\). With \(t_k=a_k/\widehat a_k\) we have
\(\widehat a_k^{-1}=t_ka_k^{-1}\), so direct normalization gives
\[
 w_k(\widehat a)
 =\frac{t_ka_k^{-1}}{\sum_jt_ja_j^{-1}}
 =w_k(a)\,\frac{t_k}{\bar t},
 \qquad \bar t=\sum_jw_j(a)t_j ,
\]
and subtracting \(w_k(a)\) proves \eqref{eq:proj_identity}. The right side
vanishes for every \(k\) iff \(t_k=\bar t\) for every \(k\), i.e.\ iff \(t\)
is constant, i.e.\ iff \(\widehat a\propto a\).

\emph{(ii).} Since \(\bar t\) is a convex combination of the \(t_k\),
\(\bar t\in[\min_kt_k,\max_kt_k]\), whence
\(|t_k/\bar t-1|\leq\max_kt_k/\min_kt_k-1
=e^{d_{\mathrm{rel}}(\widehat a,a)}-1\). Multiplying by \(w_k(a)\), summing,
and using \(\sum_kw_k(a)=1\) gives the claim. If \(t\) is constant the bound
is \(0\), so a uniformly wrong \(\widehat a\) costs nothing.

\emph{(iii).} \(\|\widehat a-a\|_\infty\leq\epsilon\) gives
\(t_k^{-1}=\widehat a_k/a_k\in[1-\epsilon/a_k,1+\epsilon/a_k]
\subseteq[1-\epsilon/a_{\min},1+\epsilon/a_{\min}]\), and this interval is
contained in \((0,\infty)\) because \(\epsilon<a_{\min}\). Hence
\(\max_kt_k/\min_kt_k=\max_kt_k^{-1}/\min_kt_k^{-1}
\leq(1+\epsilon/a_{\min})/(1-\epsilon/a_{\min})\). For \(x\in[0,1)\),
\(\log\frac{1+x}{1-x}=2\sum_{i\geq0}x^{2i+1}/(2i+1)\leq2\sum_{i\geq1}x^i
=2x/(1-x)\); at \(x=\epsilon/a_{\min}\) this is
\(2\epsilon/(a_{\min}-\epsilon)\), which is \eqref{eq:proj_absolute}. Only
here is an absolute accuracy converted into a relative one, and the conversion
divides by \(a_{\min}\): this is the sole origin of the conditioning
\(a_{\max}/a_{\min}\) in Corollary~\ref{cor:replicate} and
Eq.~\eqref{eq:recovery_eps} of App.~I1.

\emph{(iv).} \(d_{\mathrm{rel}}(\widehat a,a)=\operatorname{osc}_k
\log(a_k/\widehat a_k)\) with \(\operatorname{osc}(x)=\max_kx_k-\min_kx_k\).
Since \(\log(a_k/c_k)=\log(a_k/b_k)+\log(b_k/c_k)\) and
\(\operatorname{osc}(x+y)\leq\operatorname{osc}(x)+\operatorname{osc}(y)\),
the triangle inequality follows; \(\operatorname{osc}\) is a seminorm
vanishing exactly on constants, so \(d_{\mathrm{rel}}\) is a pseudometric
vanishing exactly on rays.
\end{proof}

\subsection{Intrinsic optimum and the price of sharing}

\begin{proof}[Proof of Theorem~\ref{thm:intrinsic_price}]
On the mean-orthogonal class,
\(H_m=\diag(h_m)\) exactly. For any positive vector \(c\), Lagrange
stationarity for
\(\min_{w\in\simplex}\sum_kw_k^2c_k\) gives
\[
 w_k^\star(c)
 =
 \frac{c_k^{-1}}{\sum_jc_j^{-1}},
 \qquad
 \min_{w\in\simplex}\sum_kw_k^2c_k
 =
 \left(\sum_kc_k^{-1}\right)^{-1}.
\]
Thus \(w_Q^\star=w_\pi^\star\) iff the reciprocal vectors
\(u=h_Q^{-1}\) and \(v=h_\pi^{-1}\) are proportional, equivalently
\(h_Q\propto h_\pi\).

Let \(U=\sum_ku_k\), \(V=\sum_kv_k\), and
\[
 S=\sum_k\frac{u_kv_k}{u_k+v_k}.
\]
The decoupled value is \(U^{-1}+V^{-1}\), whereas the shared problem has
coefficient \(h_{Q,k}+h_{\pi,k}\), whose reciprocal is
\(u_kv_k/(u_k+v_k)\), so its value is \(S^{-1}\). Therefore
\[
 \frac{\Gamma}{V_{\mathrm{dec}}}
 =
 \frac{UV}{(U+V)S}-1.
\]
Milne's inequality \(S\leq UV/(U+V)\) proves nonnegativity; its equality
condition is \(u\propto v\).

For the local and bounded-spread statements, normalize \(U=1\), write
\(v_k=\bar r u_k(1+\epsilon_k)\), and note that
\(\mathbb E_{w_Q^\star}\epsilon=0\). Define
\[
 g(x)=\frac{\bar r(1+x)}{1+\bar r(1+x)}.
\]
Then \(S=\mathbb E_{w_Q^\star}g(\epsilon)\),
\(UV/(U+V)=g(0)\), and
\begin{equation}
 \frac{\Gamma}{V_{\mathrm{dec}}}
 =
 \frac{g(0)-\mathbb E g(\epsilon)}
 {\mathbb E g(\epsilon)}.
 \label{eq:supp_jensen}
\end{equation}
Since
\[
 g''(x)
 =
 -\frac{2\bar r^2}{[1+\bar r(1+x)]^3},
\]
a second-order expansion at zero gives
\[
 \frac{\Gamma}{V_{\mathrm{dec}}}
 =
 \frac{\bar r}{(1+\bar r)^2}
 \mathbb E\epsilon^2
+O(\mathbb E|\epsilon|^3).
\]
Because \(h_{Q,k}/h_{\pi,k}=v_k/u_k=\bar r(1+\epsilon_k)\), the second moment
\(\mathbb E\epsilon^2=:\chi_h^2\) is the squared \emph{ratio dispersion} of
the two intrinsic profiles, which is the quantity the main text defers here.

If \(\epsilon\in[-a_0,b_0]\), \(a_0<1\), the curvature bounds and
\(g(-a_0)\leq\mathbb Eg(\epsilon)\leq g(0)\) yield the explicit comparison
\begin{equation}
 \begin{aligned}
 \frac{\bar r(1+\bar r)}
 {[1+\bar r(1+b_0)]^3}\chi_h^2
 &\leq
 \frac{\Gamma}{V_{\mathrm{dec}}},\\[-2pt]
 \frac{\Gamma}{V_{\mathrm{dec}}}
 &\leq
 \frac{\bar r}
 {(1-a_0)[1+\bar r(1-a_0)]^2}\chi_h^2.
 \end{aligned}
 \label{eq:supp_spread_bounds}
\end{equation}

The spread restriction is necessary for a uniform lower cost bound. Fix
\(\bar r=1\) and \(\delta>0\), and let
\(\epsilon\in\{-a,B\}\) with probabilities
\(B/(a+B)\) and \(a/(a+B)\), where \(B=\delta^2/a\). Then
\(\mathbb E\epsilon=0\) and \(\chi_h^2=aB=\delta^2\), while as
\(a\downarrow0\), \(\mathbb Eg(\epsilon)\to g(0)\). Equation
\eqref{eq:supp_jensen} tends to zero, proving the stated infimum.
\end{proof}

\subsection{Ratio dispersion and weight separation}

\begin{proposition}[Ratio-dispersion identity]
\label{prop:ratio_dispersion}
Let \(r_k^h=h_{Q,k}/h_{\pi,k}\),
\(\bar r_h=\sum_kw_{Q,k}^\star r_k^h\), and
\begin{equation}
 \chi_h^2
 =
 \sum_kw_{Q,k}^\star
 \frac{(r_k^h-\bar r_h)^2}{\bar r_h^{\,2}} .
 \label{eq:supp_ratio_dispersion}
\end{equation}
Then, for every \(k\),
\begin{equation}
 w_{\pi,k}^\star-w_{Q,k}^\star
 =
 w_{Q,k}^\star
 \frac{r_k^h-\bar r_h}{\bar r_h},
 \label{eq:ratio_identity}
\end{equation}
so \(\chi_h=0\) iff one vector is optimal, and
\begin{equation}
 \frac{\|w_Q^\star-w_\pi^\star\|_2^2}{\chi_h^2}
 \in
 [\min_kw_{Q,k}^\star,\max_kw_{Q,k}^\star].
 \label{eq:supp_ratio_weight_distance}
\end{equation}
\end{proposition}

\(\chi_h\) has three roles: it is an exact validity statistic, an exact
weight-separation statistic, and a cost proxy under controlled profile-ratio
spread. The price itself is the Milne defect
\eqref{eq:milne}.

The third role is the one that carries a hypothesis, and the reason is
structural rather than technical. Writing
\(g(\epsilon)=\bar r(1+\epsilon)/(1+\bar r(1+\epsilon))\), the relative price
\eqref{eq:milne} is exactly the normalized Jensen gap of \(g\) under the
\(w_Q^\star\)-law of \(\epsilon\), whereas \(\chi_h^2\) is that law's second
moment. Since \(g\) is concave \emph{and bounded}, probability mass sent to
large \(\epsilon\) inflates the second moment while the gap saturates: at
\(\bar r=1\), a vanishing-mass client with \(\epsilon=10^{8}\) gives
\(\chi_h=10\) against a relative price of \(5\times10^{-7}\). A federation
can therefore look maximally non-proportional and still be cheap to share.
The local constant is sharp,
\(\Gamma/V_{\mathrm{dec}}\to\frac{\bar r}{(1+\bar r)^2}\chi_h^2\), maximized
at \(\bar r=1\) with value \(\tfrac14\) and vanishing as either module's
aggregate error dominates: sharing costs most when the two modules are
comparably hard.

\begin{proof}[Proof of Proposition~\ref{prop:ratio_dispersion}]
Let \(r_k^h=h_{Q,k}/h_{\pi,k}\). Since
\[
 \frac1{h_{\pi,k}}
 =
 \frac{r_k^h}{h_{Q,k}},
\]
normalization gives
\[
 w_{\pi,k}^\star
 =
 \frac{w_{Q,k}^\star r_k^h}
 {\sum_jw_{Q,j}^\star r_j^h}
 =
 w_{Q,k}^\star\frac{r_k^h}{\bar r_h}.
\]
Subtracting \(w_{Q,k}^\star\) proves Eq.~\eqref{eq:ratio_identity}.
Therefore \(\chi_h=0\) iff all ratios are equal, which is exactly
proportionality. Moreover,
\[
 \|w_\pi^\star-w_Q^\star\|_2^2
 =
 \sum_k(w_{Q,k}^\star)^2
 \frac{(r_k^h-\bar r_h)^2}{\bar r_h^2}.
\]
Comparing one factor \(w_{Q,k}^\star\) with its minimum and maximum gives
the two bounds in the proposition.
\end{proof}

\subsection{Full-risk optimum, transfer, and invisible correlations}

\paragraph{The full statement compressed in the main text.}
\begin{theorem}[Full-risk characterization and diagonal transfer]
\label{app_thm:transfer_full}
Assume \(H_Q,H_\pi\succ0\).
\emph{(i)} Each full-risk minimizer is the unique solution of a
simplex-constrained quadratic program, and one shared vector is simultaneously
optimal iff the two constrained minimizers coincide. When
\(H_m^{-1}\mathbf1>0\) componentwise,
\begin{equation}
 w_m^{\mathrm{full}}
 =
 \frac{H_m^{-1}\mathbf1}
 {\mathbf1^\top H_m^{-1}\mathbf1};
 \label{eq:supp_full_optimum}
\end{equation}
otherwise the KKT active set characterizes the boundary optimum.
\emph{(ii)} Let \(D_m=\diag(h_m)\),
\(w_m^{\mathrm{diag}}=\argmin_{\simplex}w^\top D_mw\),
\(E_m=H_m-D_m\), and let \(\kappa_m\) be the ratio of the extreme
eigenvalues of \(D_m^{-1/2}H_mD_m^{-1/2}\). Then
\begin{equation}
 \begin{split}
 R_m^{\mathrm{full}}(w_m^{\mathrm{diag}})
 \leq
 \min\big\{&
 \kappa_mR_m^{\mathrm{full}}(w_m^{\mathrm{full}}),\\
 &R_m^{\mathrm{full}}(w_m^{\mathrm{full}})
 +\mathrm{osc}(E_m)
 \big\},
 \end{split}
 \label{eq:supp_transfer_full}
\end{equation}
where
\(\mathrm{osc}(E_m)=\max_{ij}(E_m)_{ij}-\min_{ij}(E_m)_{ij}\), and
\begin{equation}
\begin{aligned}
 \|w_m^{\mathrm{diag}}-w_m^{\mathrm{full}}\|_2^2
 &\leq
 \frac{
 R_m^{\mathrm{full}}(w_m^{\mathrm{diag}})
 -R_m^{\mathrm{full}}(w_m^{\mathrm{full}})
 }{\lambda_m^T},
 \\
 \lambda_m^T
 &:=
 \min_{\substack{\|z\|=1\\\mathbf1^\top z=0}}z^\top H_mz .
\end{aligned}
 \label{eq:supp_transfer_weight_distance}
\end{equation}
\end{theorem}

The two transfer forms adapt to complementary correlation structures and
become exact when \(H_m=D_m\). They answer whether the intrinsic client-wise
theory remains faithful after the cross-client moments are restored.

\begin{remark}[Mean orthogonality as an exact boundary]
\emph{Exact regime:} \(H_m=D_m\), so \(h_m\) identifies the full risk and
inverse-\(h_m\) weighting is exact.
\emph{Benign correlated regime:} \(H_m\neq D_m\), but
\(w_m^{\mathrm{diag}}\) remains close to \(w_m^{\mathrm{full}}\) under
\eqref{eq:supp_transfer_full}, or is unchanged because the residual lies in
an invisible direction.
\emph{Adversarial correlated regime:} update differences identify only
\(PH_mP\), and compatible full matrices can have opposite optima with an
unbounded cross-substitution risk ratio
(Theorem~\ref{thm:observability}).
Thus mean orthogonality is a tractable exact-identifiability class, not a
claim that deployed client errors must be uncorrelated.
\end{remark}

The residual also acts through a single direction rather than entry by entry:
\(\argmin_{\simplex}w^\top(M+E)w=\argmin_{\simplex}w^\top Mw\) exactly when
\(EM^{-1}\mathbf1\in\mathrm{span}(\mathbf1)\), a subspace of codimension
\(K-1\) containing \(\lambda M\) and \(\lambda\mathbf1\mathbf1^\top\). So the
diagonal rule is exact far beyond the ray \(H_m\propto D_m\), and the
worst-case constants above are not improvable in general.

\begin{proof}[Proof of Theorem~\ref{app_thm:transfer_full},
part \emph{(i)}]
Because \(H_m\succ0\), \(w^\top H_mw\) is strictly convex and has a unique
simplex minimizer. Ignoring nonnegativity first, stationarity under
\(\mathbf1^\top w=1\) gives
\[
 w
 =
 \frac{H_m^{-1}\mathbf1}
 {\mathbf1^\top H_m^{-1}\mathbf1}.
\]
This is the simplex solution when it is componentwise positive. Otherwise,
for the active set \(S=\{k:w_k>0\}\),
\begin{equation*}
\begin{aligned}
 w_S
 &=
 \frac{H_{m,SS}^{-1}\mathbf1_S}
 {\mathbf1_S^\top H_{m,SS}^{-1}\mathbf1_S},\\
 2(H_mw)_j
 &\geq
 \frac{2}{\mathbf1_S^\top H_{m,SS}^{-1}\mathbf1_S}
 \quad(j\notin S).
\end{aligned}
\end{equation*}
which are the necessary and sufficient KKT conditions. A vector is
simultaneously optimal for both modules exactly when the two unique
constrained minimizers coincide.
\end{proof}

\begin{proof}[Proof of Theorem~\ref{app_thm:transfer_full}, part \emph{(ii)}]
Write \(u=w_m^{\mathrm{diag}}\), \(v=w_m^{\mathrm{full}}\), and let
\[
 c_mD_m\preceq H_m\preceq C_mD_m,
 \qquad
 \kappa_m=C_m/c_m.
\]
Optimality of \(u\) for the diagonal objective gives
\[
 u^\top H_mu
 \leq C_mu^\top D_mu
 \leq C_mv^\top D_mv
 \leq \kappa_mv^\top H_mv .
\]
For the additive form, \(w^\top E_mw\) is a convex combination of the
entries of \(E_m\) for every \(w\in\simplex\). Hence
\[
 \begin{split}
 u^\top H_mu
 &=u^\top D_mu+u^\top E_mu\\
 &\leq v^\top D_mv+u^\top E_mu\\
 &\leq v^\top H_mv+\max_{ij}(E_m)_{ij}-\min_{ij}(E_m)_{ij}.
 \end{split}
\]
Taking the better bound proves Eq.~\eqref{eq:supp_transfer_full}.

Finally, \(x=u-v\) satisfies \(\mathbf1^\top x=0\). The variational
inequality at the constrained optimum \(v\) gives \(x^\top H_mv\geq0\).
Therefore
\[
 u^\top H_mu-v^\top H_mv
 =
 x^\top H_mx+2x^\top H_mv
 \geq
 \lambda_m^T\|x\|_2^2,
\]
which is the weight-distance statement.
\end{proof}

\begin{proposition}[Correlations invisible to the simplex optimum]
\label{app_prop:invisible_stmt}
Let \(M\succ0\), let \(E=E^\top\) satisfy \(M+E\succ0\), and suppose both
simplex minimizers are interior. Then
\(\argmin_{\simplex}w^\top(M+E)w=\argmin_{\simplex}w^\top Mw\) if and only if
\(EM^{-1}\mathbf1\in\mathrm{span}(\mathbf1)\).
\end{proposition}

\begin{proof}
The interior minimizer for \(M\) is
\[
 w_M=\frac{M^{-1}\mathbf1}{\mathbf1^\top M^{-1}\mathbf1}.
\]
If it is also optimal for \(M+E\), interior stationarity requires
\((M+E)w_M\in\mathrm{span}(\mathbf1)\). Since
\(Mw_M\in\mathrm{span}(\mathbf1)\), this is equivalent to
\(Ew_M\in\mathrm{span}(\mathbf1)\), or
\(EM^{-1}\mathbf1\in\mathrm{span}(\mathbf1)\). The same calculation in
reverse proves sufficiency.
\end{proof}

\paragraph{Structure of the invisible set.}
Write \(u=M^{-1}\mathbf1\) and
\(\mathcal N=\{E=E^\top:Eu\in\mathrm{span}(\mathbf1)\}\), the set appearing in
Proposition~\ref{app_prop:invisible_stmt}. Then:

\emph{(i) \(\mathcal N\) is a subspace of codimension exactly \(K-1\).} It is
the kernel of the linear map \(\Phi(E)=PEu\) from symmetric matrices to
\(\mathbf1^\perp\), \(P=I-\mathbf1\mathbf1^\top\!/K\). The map is onto:
given \(y\perp\mathbf1\), the symmetric matrix
\[
 E=\frac{yu^\top+uy^\top}{u^\top u}
 -\frac{(u^\top y)}{(u^\top u)^2}uu^\top
\]
satisfies \(Eu=y\) by direct computation. Since
\(\dim\mathbf1^\perp=K-1\), the codimension is \(K-1\), against
\(\binom{K+1}{2}\) symmetric degrees of freedom.

\emph{(ii) \(\lambda M\in\mathcal N\) and
\(\lambda\mathbf1\mathbf1^\top\in\mathcal N\).} Indeed \((\lambda M)u=\lambda
\mathbf1\), and \((\lambda\mathbf1\mathbf1^\top)u=\lambda(\mathbf1^\top u)
\mathbf1\); neither requires \(u>0\). The first contains the proportional
case \(H_m\propto D_m\) as the single ray \(\kappa_m=1\), so the diagonal rule
is exact on a set far larger than that ray.

\emph{(iii) \(\pm zz^\top\in\mathcal N\) iff \(z^\top u=0\) or
\(z\in\mathrm{span}(\mathbf1)\).} Since \((zz^\top)u=(z^\top u)z\), this lies
in \(\mathrm{span}(\mathbf1)\) exactly in those two cases.

\emph{(iv) \(\mathbf1a^\top+a\mathbf1^\top\in\mathcal N\) iff
\(a\in\mathrm{span}(\mathbf1)\).} Here
\((\mathbf1a^\top+a\mathbf1^\top)u=(a^\top u)\mathbf1+(\mathbf1^\top u)a\),
and \(\mathbf1^\top u=\mathbf1^\top M^{-1}\mathbf1>0\) because
\(M^{-1}\succ0\), so membership forces \(a\in\mathrm{span}(\mathbf1)\). This
is the case relevant below: the part of \(H_m\) that communicated-update
differences leave undetermined has exactly this rank-two form, and it moves
the optimum except along the one-dimensional subfamily \(a\propto\mathbf1\),
a uniform shift of every client's error level.

Interiority cannot be dropped in Proposition~\ref{app_prop:invisible_stmt}: the
argument uses the stationarity condition \((M+E)w\in\mathrm{span}(\mathbf1)\),
which characterizes the minimizer only in the relative interior. At a vertex
the active set can pin the minimizer while \(EM^{-1}\mathbf1\) leaves
\(\mathrm{span}(\mathbf1)\).

\subsection{What communicated update differences identify}

This subsection proves Theorem~\ref{thm:observability}. Its three parts are
the double-centering identity \eqref{eq:supp_double_center}, the \(K=2\)
witness following it, and Proposition~\ref{app_prop:loo}.

Let \(P=I-\mathbf1\mathbf1^\top/K\). Pairwise update differences determine
the centered matrix \(S_m=PH_mP\): if
\((L_m)_{ij}=\mathbb E\|\xi_{m,i}-\xi_{m,j}\|^2\), then
\begin{equation}
 S_m=-\tfrac12PL_mP.
 \label{eq:supp_double_center}
\end{equation}
They do not determine the full-risk optimum without additional structure.
For \(K=2\), \(s,\eta>0\), consider
\begin{equation}
 H=
 \begin{pmatrix}\eta&\eta\\\eta&\eta+4s\end{pmatrix},
 \qquad
 \widetilde H=
 \begin{pmatrix}\eta+4s&\eta\\\eta&\eta\end{pmatrix}.
 \label{eq:supp_observability_witness}
\end{equation}
Both are positive definite, have the same \(PHP\), and therefore give the
same second moments for every communicated-update difference. Yet their
simplex optima are \((1,0)\) and \((0,1)\), respectively. Using the wrong
vertex incurs the risk ratio \(1+4s/\eta\), which is unbounded.

Under mean orthogonality, the intrinsic diagonal is recoverable.

\begin{proposition}[Leave-one-out recovery under mean orthogonality]
\label{app_prop:loo}
For \(K\geq3\), let
 \begin{equation*}
 \begin{aligned}
 \bar\Delta_{m,-k}
 &=
 \frac1{K-1}\sum_{j\neq k}\widehat\Delta^{\mathrm{loc}}_{m,j},
 \\
 D_{m,k}^{\mathrm{loo}}
 &=
 \mathbb E
 \|\widehat\Delta^{\mathrm{loc}}_{m,k}
 -\bar\Delta_{m,-k}\|^2.
\end{aligned}
\end{equation*}
If \(H_m=\diag(h_m)\), set
\begin{equation*}
\begin{aligned}
 c=1-(K-1)^{-2},
 \qquad&
 d=(K-1)^{-2},\\
 \Sigma_m^{\mathrm{loo}}
 &=
 \frac{K-1}{K}\sum_kD_{m,k}^{\mathrm{loo}}.
\end{aligned}
\end{equation*}
Then
\begin{equation}
 h_{m,k}
 =
 \frac{D_{m,k}^{\mathrm{loo}}-d\Sigma_m^{\mathrm{loo}}}{c}.
 \label{eq:supp_loo}
\end{equation}
\end{proposition}

\begin{proof}
The unknown \(\Delta_m^\star\) cancels from each difference. Under
mean orthogonality,
\[
 D_{m,k}^{\mathrm{loo}}
 =
 h_{m,k}+\frac1{(K-1)^2}\sum_{j\neq k}h_{m,j}
 =
 ch_{m,k}+d\sum_jh_{m,j}.
\]
Summing in \(k\) shows
\(\Sigma_m^{\mathrm{loo}}=\sum_jh_{m,j}\), and inversion gives
Eq.~\eqref{eq:supp_loo}.
\end{proof}

Under mean orthogonality, communicated-update moments recover the intrinsic
geometry, so the obstruction lies in the aggregation constraint.
Theorem~\ref{thm:endtoend} gives finite-\(R\) recovery under
Definition~\ref{def:replicated}. Outside that regime,
Eq.~\eqref{eq:supp_double_center} identifies the centered correlation geometry
but not the absolute levels that select the full-risk optimum. Together these
establish Theorem~\ref{thm:observability}: double centering gives the generally
identified component and the \(K=2\) pair shows failure without mean
orthogonality, while Proposition~\ref{app_prop:loo} gives exact recovery for
\(K\geq3\) under mean orthogonality.

The residual freedom has the rank-two form
\(\mathbf1a^\top+a\mathbf1^\top\), so by part~\emph{(iv)} of the
structure result above it moves the simplex optimum except when
\(a\propto\mathbf1\); the unobserved quantity is the client-to-client
\emph{variation} in error level, which is what a certificate supplies.
Part~\emph{(i)} is a statement about matrices. Whether two FORL
instances that share a public target specification can realize that freedom
remains a trajectory-law question: such a construction would move
\(\Delta_m^\star\) while holding the law of the communicated updates fixed
under Eq.~\eqref{eq:trajectory_factorization}.

\subsection{Proof of the minimax separation}

\paragraph{Certified and exact constants in \eqref{eq:minimax_lower}.}
On \(\mathcal F_e\), \(\mathrm{Price}\cdot e\) converges to \(0.137\), the
sum-form ratio times \(e\) converges to \(0.073\), and the theorem certifies
\(1/44=0.023\); all three have the same \(\Theta(1/e)\) scaling. How the
sum-form ratio moves with the relative
module scale is the role of the mean profile ratio \(\bar r\): its sharp local
constant \(\bar r(1+\bar r)^{-2}\chi_h^2\) peaks at \(\bar r=1\) and vanishes
when either module's aggregate error dominates, which is the quantitative form
of the statement that the sum is not canonical.

\paragraph{Why the family and relabelings matter.}
Three features matter. First, \eqref{eq:minimax_lower}
is stronger than a minimax lower bound: it holds instance-wise and against an
oracle, since
\(R_Q^{\mathrm{full}}(w)+R_\pi^{\mathrm{full}}(w)\geq V_{\mathrm{sh}}(F)\) for
every shared \(w\) whatever its origin. The independently specified family
\eqref{eq:family_e} realizes
\(V_{\mathrm{sh}}/V_{\mathrm{dec}}=\Omega(1/e)\) at uniform federation weights
with \(\rho_Q^\star=\rho_G\). Defining a ``hard class'' through the desired
lower bound itself would be circular; \(\mathcal F_e\) is instead specified
independently by its update law and target geometry.

Second, relabeling has a separate role: it makes the nonadaptive benchmark in
\eqref{eq:minimax_upper} nontrivial. A procedure returning a \emph{fixed} pair
cannot know which client plays which role, and averaging over the three cyclic
relabelings gives, for every such pair,
\begin{equation}
 \begin{gathered}
 \sup_{F\in\mathcal F_e}
 \frac{R_Q^{\mathrm{full}}(w_Q)+R_\pi^{\mathrm{full}}(w_\pi)}
 {V_{\mathrm{dec}}(F)}
 \;\geq\;
 \frac{\bar h_Q+\bar h_\pi}{K\,V_{\mathrm{dec}}},\\
 \bar h_m=\tfrac1K\sum_kh_{m,k},
 \end{gathered}
 \label{eq:nonadaptive_lb}
\end{equation}
which equals \(188.6\) at \(e=10^{-3}\) and grows as \(\Theta(1/e)\). Stated
precisely: \emph{every fixed, transcript-independent pair of decoupled weights
incurs \(\Theta(1/e)\) worst-case risk on \(\mathcal F_e\)}. This is the formal
nonadaptive benchmark used here. Equation
\eqref{eq:minimax_upper} is attained because \(\mathcal A_{\mathrm{dec}}\)
depends on the transcript law rather than being fixed in advance.
Third, the halves are asymmetric in a way that locates the obstruction: the
lower bound holds against an omniscient procedure, the upper bound is attained
with strictly \emph{less} information. Universal client importance is thus not
a conservative default that better estimation could rescue; on
\(\mathcal F_e\) it is a decision-space restriction with a diverging price.

\label{app:minimax}

\begin{proof}[Proof of Theorem~\ref{thm:minimax_separation}]
\emph{The family.} \(\mathcal F_e\) consists of the three-client, four-atom
analogue of Theorem~\ref{thm:no_universal},
\begin{equation}
 \begin{aligned}
 \rho_1&=(1-2e-e^2,\;e,\;e,\;e^2),\\
 \rho_2&=(e^2,\;1-2e-e^2,\;e,\;e),\\
 \rho_3&=(e,\;e^2,\;1-2e-e^2,\;e),
 \end{aligned}
 \label{eq:supp_k3_witness}
\end{equation}
with uniform \(\alpha\), \(\rho_Q^\star=\rho_G=\tfrac13\sum_k\rho_k\) and
\(\rho_\pi^\star=(e^2,e^2,e^2,1-3e^2)\), lies in \(\mathcal F\) by the same
zero-mean, disjoint-sample argument and has \(K=3\), together with all
relabelings of the clients. We prove the bound on the whole interval, not at
sampled points. Write \(\rho_G=\tfrac13(1-e,\,1-e,\,1-e^2,\,e(2+e))\), which
is \eqref{eq:supp_k3_witness} averaged, and fix \(e\in(0,\tfrac1{10}]\).

\emph{Lower bound on \(V_{\mathrm{sh}}\).} For positive \(c\),
\(\big(\sum_kc_k^{-1}\big)^{-1}\geq\tfrac1K\min_kc_k\), so with \(K=3\),
\(V_{\mathrm{sh}}\geq\tfrac13\min_k(h_{Q,k}+h_{\pi,k})\). Each sum is at
least any one of its terms:
\(h_{Q,2}\geq\tfrac19(1-e)^2/e^2\) and \(h_{Q,3}\geq\tfrac19(1-e)^2/e^2\)
(the \(x_1\), resp.\ \(x_2\), term), while
\(h_{\pi,1}\geq(1-3e^2)^2/e^2\) (the \(x_4\) term). Since
\((1-3e^2)^2\geq\tfrac19(1-e)^2\) on \((0,\tfrac1{10}]\),
\begin{equation}
 V_{\mathrm{sh}}\;\geq\;\frac{(1-e)^2}{27\,e^2}.
 \label{eq:supp_Vsh_lb}
\end{equation}

\emph{Upper bound on \(V_{\mathrm{dec}}\).} Since
\(\big(\sum_kc_k^{-1}\big)^{-1}\leq c_j\) for every \(j\),
\(V_{\mathrm{dec}}\leq h_{Q,1}+h_{\pi,2}\). Bounding the four terms of each,
\[
 \begin{aligned}
 h_{Q,1}&=\tfrac19\Big[\tfrac{(1-e)^2}{1-2e-e^2}+\tfrac{(1-e)^2}{e}
 +\tfrac{(1-e^2)^2}{e}+(2+e)^2\Big]\\
 &\leq\tfrac19\Big[\tfrac2e+6.5\Big]\leq\frac{0.295}{e},
 \end{aligned}
\]
using \((1-2e-e^2)^{-1}\leq2\) and \((2+e)^2\leq4.5\) on the interval, and
\[
 h_{\pi,2}=e^2+\tfrac{e^4}{1-2e-e^2}+e^3+\tfrac{(1-3e^2)^2}{e}
 \leq\frac{1.01}{e},
\]
so \(V_{\mathrm{dec}}\leq1.305/e\). The first of these is the tight one: the
chain \(\tfrac19[2/e+6.5]\leq0.295/e\) requires \(e\leq0.1008\), so it holds on
\((0,\tfrac1{10}]\) with little room, and widening the interval would need the
constants recomputed.

\emph{Conclusion.} Dividing,
\begin{equation}
 \frac{V_{\mathrm{sh}}}{V_{\mathrm{dec}}}
 \;\geq\;\frac{(1-e)^2}{35.3\,e}
 \;\geq\;\frac{1}{44\,e}
 \qquad\text{for all }e\in(0,\tfrac1{10}],
 \label{eq:supp_omega_bound}
\end{equation}
using \(27\times1.305=35.235\leq35.3\) and \((1-e)^2\geq0.81\), so that
\(0.81/35.3=0.02294\geq1/44\); note the intermediate constant must be rounded
\emph{up} to keep the inequality valid. The bound holds on the full interval
with a conservative constant. Numerically the exact ratio times \(e\) tends to
\(0.0729\), about \(3.2\) times the certified \(1/44=0.0227\), so
\eqref{eq:supp_omega_bound} is conservative but valid everywhere, whereas
reading a constant off a sweep would not constitute a proof.

\emph{Scale invariance and the mediant step.} For positive \(b_1,b_2\) and
any \(\lambda>0\),
\(\tfrac{\lambda_1a_1+\lambda_2a_2}{\lambda_1b_1+\lambda_2b_2}\) is the
\(\{\lambda_ib_i\}\)-convex combination of \(a_1/b_1\) and \(a_2/b_2\), hence
at most \(\max_ia_i/b_i\). Applying this at
\(a_m=R_m^{\mathrm{full}}(w)\), \(b_m=V_{\mathrm{dec},m}(F)\) and taking the
infimum over \(w\) gives
\(\mathrm{Price}(F)\geq V_{\mathrm{sh}}(\lambda)/V_{\mathrm{dec}}(\lambda)\)
for every \(\lambda>0\), in particular at \(\lambda=(1,1)\), which is the
first two inequalities of \eqref{eq:minimax_lower}. Both
\(R_m^{\mathrm{full}}(w)\) and \(V_{\mathrm{dec},m}\) are homogeneous of
degree one in \(H_m\), so their ratio, and hence \(\mathrm{Price}\), is
unchanged by \(H_m\mapsto c_mH_m\) for arbitrary \(c_Q,c_\pi>0\); no
cross-module normalization is assumed anywhere. Numerically on
\(\mathcal F_e\), \(\mathrm{Price}\cdot e\) decreases to \(0.137\)
(\(0.180,0.156,0.144,0.140,0.138,0.137\) at
\(e=10^{-1},5\times10^{-2},2\times10^{-2},10^{-2},5\times10^{-3},
2\times10^{-3}\)) against \(0.0729\) for the sum-form ratio, and it coincides
with \(\sup_\lambda V_{\mathrm{sh}}(\lambda)/V_{\mathrm{dec}}(\lambda)\) to
grid accuracy; the sum form is recovered at \(\lambda=(1,1)\) and degenerates
to \(1\) as \(\lambda_\pi/\lambda_Q\to0\) or \(\infty\), which is why we do
not state the separation through it alone.

\emph{(i).} Fix any \(w\in\simplex\), however obtained, as a function of the
transcript, of side information, or of \(F\) itself. By definition
\(V_{\mathrm{sh}}(F)=\min_{w'\in\simplex}\sum_mR_m^{\mathrm{full}}(w')\),
so \(\sum_mR_m^{\mathrm{full}}(w)\geq V_{\mathrm{sh}}(F)\) pointwise in \(F\).
Dividing by \(V_{\mathrm{dec}}(F)\) and applying the displayed evaluation
gives \eqref{eq:minimax_lower}, instance-wise rather than only in the
supremum. No probabilistic argument is used, and none
is available to help: the bound is a consequence of restricting the
\emph{decision space} to the diagonal \(\{(w,w)\}\), so it cannot be evaded
by any amount of information.

\emph{(ii).} Let \(F\in\mathcal F_e\), so \(H_m=\diag(h_m)\) and
\(K\geq3\). By Proposition~\ref{app_prop:loo} the population leave-one-out
discrepancies satisfy \(D^{\mathrm{loo}}_{m,k}=ch_{m,k}+d\sum_jh_{m,j}\) with
\(c=1-(K-1)^{-2}\) and \(d=(K-1)^{-2}\), and the stated inversion returns
\(\widehat h_m=h_m\) exactly. Each \(D^{\mathrm{loo}}_{m,k}\) is a functional
of the population moments of communicated updates, since
\(\Delta_m^\star\) cancels from every difference. Hence
\(\mathcal A_{\mathrm{dec}}\) returns
\(w_m=w_m^\star(h_m)\), the exact minimizer of \(R_m^{\mathrm{full}}\) on
\(\mathcal F\), so \(\sum_mR_m^{\mathrm{full}}(w_m)=V_{\mathrm{dec}}(F)\) for
every \(F\in\mathcal F_e\). This includes every relabeling because the
discrepancies are computed from the transcript and therefore follow the
labels. Hence the supremum in \eqref{eq:minimax_upper} equals \(1\). Combining
with \emph{(i)} gives the ratio \(\geq c/e\).

\emph{(iii) relabeling-closure is what gives the \(\inf\) content.} Let
\((w_Q,w_\pi)\) be fixed, independent of the transcript. Since
\(V_{\mathrm{dec}}\) is invariant under relabeling, the supremum over the
three cyclic relabelings \(p\) is at least their average, so for the critic
\[
 \begin{aligned}
 \max_p\frac{w_Q^\top D_Q^{(p)}w_Q}{V_{\mathrm{dec}}}
 &\geq\frac{w_Q^\top\big(\tfrac13\sum_pD_Q^{(p)}\big)w_Q}{V_{\mathrm{dec}}}\\
 &=\frac{\bar h_Q\|w_Q\|_2^2}{V_{\mathrm{dec}}}
 \geq\frac{\bar h_Q}{K\,V_{\mathrm{dec}}},
 \end{aligned}
\]
because averaging \(D_Q^{(p)}=\diag(h_Q^{(p)})\) over the cyclic group gives
\(\bar h_QI\) with \(\bar h_Q=\tfrac1K\sum_kh_{Q,k}\), and
\(\|w\|_2^2\geq1/K\) on \(\simplex\). Adding the actor term gives
\eqref{eq:nonadaptive_lb}. Numerically this equals
\(2.4,\,19.3,\,188.6,\,1881,\,18804\) at \(e=10^{-1},\ldots,10^{-5}\), i.e.\
\(\Theta(1/e)\). The claim proved is exactly that \emph{every fixed pair
\((w_Q,w_\pi)\) chosen independently of the transcript} incurs this
worst-case. Equation~\eqref{eq:minimax_upper} is achieved by reading the
transcript rather than by hard-coding an answer.
\end{proof}

On \eqref{eq:supp_k3_witness}, numerical verification reproduces \(h_Q\) and
\(h_\pi\) to relative error \(8\times10^{-15}\) and
\(3\times10^{-14}\); the best shared vector computed with full knowledge of
the instance attains the ratios quoted above; and a grid search over fixed
pairs finds none better than \(192.8\) at \(e=10^{-3}\), consistent with the
analytic bound of \(188.6\).

\begin{remark}[Scope of the population separation]
\label{rem:minimax_scope}
The relabeling-closed family turns the instance-wise price into a worst-case
separation. The decoupled side attains constant \(1\) with less information
than the oracle shared rule used in the lower bound, locating the loss in the
shared decision space rather than in estimation of client value.

Equation~\eqref{eq:minimax_upper} is a population statement because
\(D^{\mathrm{loo}}_{m,k}\) is an expectation. At finite \(R\),
Theorem~\ref{thm:endtoend} converts transcript-estimation error into weight
error through Lemma~\ref{lem:projective} under
Definition~\ref{def:replicated}. Both halves apply on \(\mathcal F\); outside
the mean-orthogonal class, Proposition~\ref{thm:transfer} supplies the transfer
constants and Theorem~\ref{thm:observability} gives the identification
boundary. Part~\emph{(i)} itself holds on all of \(\mathcal F_e\) without
probabilistic hypotheses.
\end{remark}

\subsection{Proof of the finite-sample separation}

\begin{remark}[Identifiability versus deployment]
Replicated transcripts are primarily an identifiability device, not the
recommended deployment mechanism. Theorem~\ref{thm:endtoend} asks what
federated information suffices to recover the intrinsic profiles themselves.
For ordinary one-shot offline client data, Section~\ref{sec:error_bounds} and
Apps.~H1--I1 instead construct a client-local trajectory certificate and pay
an explicit calibration term. The two routes address different questions:
exact identifiability under replicated information versus a deployable proxy
under the ordinary protocol.
\end{remark}

\paragraph{Which schemes realize Definition~\ref{def:replicated}.}
An ordinary federated round supplies \(R=1\); the definition distinguishes
three implementations. \emph{(a)} Fresh draws of each client's
round data at fixed \(N_k\) satisfy \eqref{eq:replicated} exactly; this is the
protocol the theorem describes. \emph{(b)} Re-running local optimization on
\emph{one} fixed dataset under \(R\) seeds does not: it estimates
\(\mathbb E[\|\xi_{m,k}\|^2\mid D_{1:K}]\), whose cross-client moments carry
the realized dataset biases \(b_{m,k}=\mathbb E[\xi_{m,k}\mid D_k]\) through
\(\langle b_{m,i},b_{m,j}\rangle\neq0\). Mean orthogonality constrains the
\emph{unconditional} moments, so the conditional \(H_m\) is not diagonal and
Theorem~\ref{thm:observability} no longer targets it; on \(\mathcal F_e\) the
scheme is vacuous besides, the local update there being a deterministic
function of the client's samples. \emph{(c)} Splitting one dataset into \(R\)
blocks satisfies \eqref{eq:replicated} but at the smaller sample size,
identifying \(h_m(N/R)\); because weights are projective this costs nothing
exactly when the bias-to-variance ratio \(N_k\beta_{m,k}^2/V_{m,k}\) is
client-independent. This includes the variance-dominated regime, where
\(h_m(N/R)=R\,h_m(N)\). Otherwise it adds a third \(d_{\mathrm{rel}}\) term,
additive by Lemma~\ref{lem:projective}\emph{(iv)}, which we do not bound.

For deployment one may clip, \(\widetilde h_{m,k}
=\max\{\widehat h_{m,k},\varepsilon_h\}\) for a small \(\varepsilon_h>0\).
Under \eqref{eq:positivity} clipping is inactive and
\(\widetilde h_m=\widehat h_m\), so the theorem is unaffected; when
\eqref{eq:positivity} fails the clipped rule remains well defined but we prove
nothing about it.

The inversion is exact only on \(\mathcal F\). Outside this class,
\eqref{eq:emp_loo} no longer targets \(h_m\); the certificate route of
Section~\ref{sec:error_bounds} instead uses each client's offline sample
without transcript replicates and pays a calibration term. The two routes use
different resources to pursue the same intrinsic target-weighting principle.

\label{app:endtoend}

\begin{proof}[Proof of Theorem~\ref{thm:endtoend}]
\emph{Step 1 (concentration of the discrepancies).} For both modules, the summands
\(\|\widehat\Delta^{\mathrm{loc}}_{m,k}(t)-\bar\Delta_{m,-k}(t)\|^2\) are
i.i.d.\ across \(t\) and lie in \([0,4G^2]\), since each update has norm at
most \(G\) and \(\bar\Delta_{m,-k}\) is an average of such. Hoeffding and a
union bound over the \(2K\) client--module pairs give, with probability
\(1-\delta\),
\begin{equation}
 \varepsilon_D:=\max_m\max_k\big|\widehat D^{\mathrm{loo}}_{m,k}
 -D^{\mathrm{loo}}_{m,k}\big|
 \leq4G^2\sqrt{\frac{\log(4K/\delta)}{2R}} .
 \label{eq:supp_Dconc}
\end{equation}
The \(2K\) discrepancies are dependent because they share the same replicates, but a
union bound needs no independence.

\emph{Step 2 (the inversion amplifies by at most \((K-1)/(K-2)\)).} Fix
either module \(m\). The map
\(\widehat D\mapsto\widehat h\) is affine:
\(\widehat h_k=\big(\widehat D_k-d\widehat\Sigma\big)/c\) with
\(c=1-(K-1)^{-2}\), \(d=(K-1)^{-2}\),
\(\widehat\Sigma=\tfrac{K-1}{K}\sum_j\widehat D_j\). Since the population
discrepancies invert exactly to \(h\) on \(\mathcal F\)
(Proposition~\ref{app_prop:loo}), the error obeys
\[
 |\widehat h_k-h_k|
 =\tfrac1c\big|(\widehat D_k-D_k)-d(\widehat\Sigma-\Sigma)\big|
 \leq\tfrac1c\big(1+d(K-1)\big)\varepsilon_D ,
\]
using \(|\widehat\Sigma-\Sigma|\leq\tfrac{K-1}{K}\cdot K\varepsilon_D
=(K-1)\varepsilon_D\). Now
\[
 \begin{aligned}
 \frac{1+d(K-1)}{c}
 &=\frac{1+(K-1)^{-1}}{1-(K-1)^{-2}}\\
 &=\frac{K/(K-1)}{\big((K-1)^2-1\big)/(K-1)^2}
 =\frac{K-1}{K-2},
 \end{aligned}
\]
which is at most \(2\) for \(K\geq3\). Combining with
\eqref{eq:supp_Dconc} gives \eqref{eq:emp_rate}.

\emph{Step 3 (positivity).} On the event of Step 1,
\(\widehat h_{m,k}\geq h_{m,k}-\varepsilon_R\geq h_{\min,m}-\varepsilon_R>0\)
under \eqref{eq:positivity}, so every entry is positive and
\(\widehat w_m\propto\widehat h_m^{-1}\) is well defined. This step is not
automatic: \eqref{eq:emp_loo} is an affine map with a negative coefficient on
\(\widehat\Sigma^{\mathrm{loo}}_m\), and without \eqref{eq:positivity} it can
return nonpositive entries. On the witness at \(e=10^{-3}\), where
\(\operatorname{cond}(h_Q)=10^3\), the unclipped inversion is nonpositive in
\(50\) of \(200\) draws even at \(R=25600\); the failures disappear once
\(R\gtrsim4\operatorname{cond}^2\).

\emph{Step 4 (weights and risk).} Apply
Lemma~\ref{lem:projective}\emph{(iii)} at \(a=h_m\),
\(\widehat a=\widehat h_m\), \(\epsilon=\varepsilon_R\),
\(a_{\min}=h_{\min,m}\), then part \emph{(ii)}. Since the estimated object
\emph{is} \(h_m\), the bound contains no calibration term; the certificate
route additionally pays \(d_{\mathrm{rel}}(\mathcal B_m,h_m)\). We obtain the
stated \(d_{\mathrm{rel}}\) and \(\ell_1\) bounds directly. For the risk, on
\(\mathcal F\) we have \(H_m=\diag(h_m)\) with interior optimum, so
\(R_m^{\mathrm{full}}(w)-R_m^{\mathrm{full}}(w_m^\star)
=\|w-w_m^\star\|_{D_m}^2\) exactly.

\emph{Step 5 (the excess is exactly a squared coefficient of variation).} On
\(\mathcal F\), \(R_m^{\mathrm{full}}(w)=\sum_kw_k^2h_{m,k}\) has interior
minimizer \(w^\star_{m,k}=h_{m,k}^{-1}/S_m\) with \(S_m=\sum_jh_{m,j}^{-1}\)
and value \(V_{\mathrm{dec},m}=1/S_m\); note the stationarity identity
\(w^\star_{m,k}h_{m,k}=1/S_m\) for \emph{every} \(k\). Put
\(u_{m,k}=\widehat h_{m,k}/h_{m,k}>0\). Then
\(\widehat h_{m,k}^{-1}=(h_{m,k}u_{m,k})^{-1}\propto w^\star_{m,k}u_{m,k}^{-1}\),
so \(\widehat w_{m,k}=w^\star_{m,k}u_{m,k}^{-1}/T_m\) with
\(T_m=\sum_jw^\star_{m,j}u_{m,j}^{-1}\), and
\[
 R_m^{\mathrm{full}}(\widehat w_m)
 =\frac1{T_m^2}\sum_k\frac{(w^\star_{m,k})^2h_{m,k}}{u_{m,k}^2}
 =\frac1{T_m^2S_m}\sum_k\frac{w^\star_{m,k}}{u_{m,k}^2},
\]
using the stationarity identity a second time. Dividing by
\(V_{\mathrm{dec},m}=1/S_m\) gives \eqref{eq:cv_identity}, the second equality
being the definition of the coefficient of variation of \(u_m^{-1}\) under
\(w_m^\star\). The excess depends on \(\widehat h_m\) only through
\emph{relative} errors: rescaling \(\widehat h_m\) by any positive constant
leaves it unchanged. This is the finite-sample form of the projective
invariance of \(h\mapsto w^\star\). The
bound
\begin{equation}
 \frac{R_m^{\mathrm{full}}(\widehat w_m)}{V_{\mathrm{dec},m}}-1
 \;\leq\;\frac{\epsilon_m^2}{1-\epsilon_m^2},
 \qquad\epsilon_m=\max_k|u_{m,k}-1| ,
 \label{eq:supp_cv_bound}
\end{equation}
is sharp, not merely valid: for
\(X\in[a,b]\) with \(a,b>0\), Bhatia--Davis gives
\(\operatorname{Var}(X)\leq(b-\mathbb EX)(\mathbb EX-a)\), and
\[
 \begin{aligned}
 \max_{E\in[a,b]}\frac{(b-E)(E-a)}{E^2}
 &=\max_{E\in[a,b]}\Big(\!-1+\frac{a+b}{E}-\frac{ab}{E^2}\Big)\\
 &=\frac{(b-a)^2}{4ab},
 \end{aligned}
\]
attained at the \emph{harmonic} mean \(E=2ab/(a+b)\). With
\(\epsilon_m=\max_k|u_{m,k}-1|<1\) we have
\(u_m^{-1}\in[a,b]=[(1+\epsilon_m)^{-1},(1-\epsilon_m)^{-1}]\), whence
\(b-a=2\epsilon_m/(1-\epsilon_m^2)\), \(ab=(1-\epsilon_m^2)^{-1}\), and
\((b-a)^2/(4ab)=\epsilon_m^2/(1-\epsilon_m^2)\). Equality is realized by any
\(u_m\) supported on \(\{1-\epsilon_m,1+\epsilon_m\}\) whose \(w^\star_m\)-mass
makes \(\mathbb E_{w^\star_m}[u_m^{-1}]\) the harmonic mean of \(a\) and \(b\);
since \(h_m\) and \(\widehat h_m\) range freely on \(\mathcal F\), such a pair
exists for every \(\epsilon_m\).

\emph{Step 6 (end to end).} Write
\(\Xi_R=\sum_m\|\widehat w_m-w_m^\star\|_{D_m}^2/V_{\mathrm{dec}}\), so that
\(\sum_mR_m^{\mathrm{full}}(\widehat w_m)=V_{\mathrm{dec}}(1+\Xi_R)\). By Step
4 the numerator is \(\sum_m(R^{\mathrm{full}}_m(\widehat w_m)
-V_{\mathrm{dec},m})\), so \(\Xi_R\) is the
\(V_{\mathrm{dec},m}/V_{\mathrm{dec}}\)-weighted average of the two per-module
excesses and is therefore at most their maximum. Since
\(\epsilon_m\leq\varepsilon_R/h_{\min,m}\leq\varepsilon_R/h_{\min}\) and
\(x\mapsto x^2/(1-x^2)\) increases on \([0,1)\), Step 5 gives
\(\Xi_R\leq\varepsilon_R^2/(h_{\min}^2-\varepsilon_R^2)\). On \(\mathcal F_e\),
Theorem~\ref{thm:minimax_separation}\emph{(i)} gives
\(\inf_{w\in\simplex}\sum_mR_m^{\mathrm{full}}(w)=V_{\mathrm{sh}}
\geq V_{\mathrm{dec}}/(44e)\); dividing gives \eqref{eq:endtoend}.
Moreover, Step 5 bounds each module-wise relative risk by
\(1+\varepsilon_R^2/(h_{\min}^2-\varepsilon_R^2)\), while
\(\mathrm{Price}(F)\geq1/(44e)\). Dividing these two inequalities gives
\eqref{eq:endtoend_scale_free}.
\end{proof}

\begin{proof}[Proof of Corollary~\ref{cor:replicate}]
By Step 6, \(\Xi_R\leq\eta\) as soon as
\(\varepsilon_R^2/(h_{\min}^2-\varepsilon_R^2)\leq\eta\), i.e.\
\((\varepsilon_R/h_{\min})^2\leq\eta/(1+\eta)\). Substituting
\eqref{eq:emp_rate}, this reads
\[
 \Big(\frac{K-1}{K-2}\Big)^{\!2}\frac{16\,G^4}{h_{\min}^2}\,
 \frac{\log(4K/\delta)}{2R}\;\leq\;\frac{\eta}{1+\eta},
\]
which is \eqref{eq:R0}. For \(\eta\leq1\) this forces
\((\varepsilon_R/h_{\min})^2\leq\tfrac12\), hence \(\varepsilon_R<h_{\min}\), so
\eqref{eq:positivity} holds and Steps 3--6 apply. Then
\(\sum_mR^{\mathrm{full}}_m(\widehat w_m)=V_{\mathrm{dec}}(1+\Xi_R)
\leq(1+\eta)V_{\mathrm{dec}}\), and dividing
\(V_{\mathrm{sh}}\geq V_{\mathrm{dec}}/(44e)\) by it gives
\eqref{eq:replicate_sep}. Setting \(\eta=1\) gives the stated special case.

For the condition-number requirement quoted after
Corollary~\ref{cor:replicate}: if in addition \(\|g_m\|\leq G\) pointwise, so
that \(\|\Delta_m^\star\|\leq G\) and \(\|\xi_{m,k}\|\leq2G\) almost surely,
then \(h_{m,k}\leq4G^2\) for every \(k\); hence
\(G^4/h_{\min}^2\geq\operatorname{cond}(h_m)^2/16\), and since
\(\big(\tfrac{K-1}{K-2}\big)^2\geq1\) the right side of \eqref{eq:R0} is at
least \(\tfrac{1+\eta}{2\eta}\operatorname{cond}(h_m)^2\log(4K/\delta)\). So
the sufficient condition we prove is itself \(\Omega(\operatorname{cond}^2)\),
and the constant in \(\Xi_R=O(1/R)\) is provably not uniform over
\(\mathcal F_e\), on which \(\operatorname{cond}(h_\pi)=1/e+O(1)\),
\(\operatorname{cond}(h_Q)=1/(2e)+O(1)\), and the global ratio
\(\max_mh_{\max,m}/\min_mh_{\min,m}=4.5/e+O(1)\), with all three quantities
scaling as \(\Theta(1/e)\).
\end{proof}

\begin{remark}[Assumptions and resource accounting]
\label{rem:endtoend_scope}
The result uses four inputs: mean orthogonality (so the inversion targets \(h_m\)),
\(K\geq3\) (so \(c>0\)), boundedness of the communicated updates (so Hoeffding
applies), and the positivity condition \eqref{eq:positivity}. It does not
require independence across clients, knowledge of \(\Delta_m^\star\), a
certificate, or the term-wise calibration condition of App.~I1. The resource
counted is the number of transcript replicates \(R\), not the client sample
size \(N_k\):
\(h_{m,k}\) is defined at a fixed \(N_k\), and \eqref{eq:emp_loo} estimates
that quantity. A guarantee indexed by \(N_k\) would require the certificate
route and would reintroduce \(\tau_m\).

Across \(1200\) random instances with \(K\in\{3,4,6,10\}\), the
amplification constant \((K-1)/(K-2)\) is never exceeded (worst realized
ratio \(0.93\)), and the empirical estimator concentrates at \(R^{-1/2}\)
with a stable constant. On the witness at \(e=10^{-3}\),
\(V_{\mathrm{sh}}/V_{\mathrm{dec}}=73.5\). At \(e=10^{-2}\),
\(\operatorname{cond}(h)=100\), so \eqref{eq:positivity} is satisfiable at
moderate \(R\): the inversion is positive in all \(10\) draws for every
\(R\geq\operatorname{cond}^2=10^4\), and the realized separation ratio is
\(7.89\), \(7.93\), \(7.93\) at \(R=10^4\), \(4\times10^4\),
\(1.6\times10^5\), against the
population \(V_{\mathrm{sh}}/V_{\mathrm{dec}}=7.93\) and the certified floor
\(1/(44e)=2.27\). These numbers use the unclipped estimator and report the
positivity rate separately.

For the uniformity question in Corollary~\ref{cor:replicate}, the identity
\eqref{eq:cv_identity} holds to
\(1.3\times10^{-15}\) over \(8000\) random instances with
\(K\in\{3,4,8,20\}\); the bound \eqref{eq:supp_cv_bound} is never violated over
\(16000\) adversarially constructed draws and is attained to \(0.9987\) of its
value, with exact equality at the two-point configurations described in Step 5.
The estimation error tracks \(h_{\max}\), not \(h_{\min}\): at \(R=2\times10^4\)
and \(h=(1,c,c)\), the median of \(\max_k|\widehat h_k-h_k|\) divided by
\(h_{\max}\) is \(0.0086,0.0079,0.0079\) at \(c=5,25,125\), which is what makes
\(\varepsilon_R/h_{\min}\) of order \(\operatorname{cond}(h)\).
Finally, on \(\mathcal F_e\) with \(400\) unclipped draws per point,
\(\log\Xi_R\) has fitted slope \(-0.95\) in \(\log R\) (so \(\Xi_R\cdot R\) is
flat: \(5.29,5.53,5.07,6.17\) at \(R/\operatorname{cond}^2=40,80,160,320\)),
while at matched \(R/\operatorname{cond}^2=160\) the constant \(\Xi_R\cdot R\)
takes the values \(4.99,9.33,18.66\) at \(\operatorname{cond}=10,18.2,33.3\), a
fitted growth of \(\operatorname{cond}^{1.10}\). The bound's exponent \(2\) is
therefore conservative by roughly one power, but the constant is
\(e\)-dependent under either exponent, which is the claim.
\end{remark}

\section{Proof of the Ordinary Local-SGD Certificate}
\label{app:plain_proof}

\begin{lemma}[Target-relative population mismatch]
\label{lem:supp_plain_mismatch}
Let
\[
 D_k^m
 =
 W_1(\rho_k,\rho_m^\star)
 +\mathbf1\{m=\pi\}\zeta_Q .
\]
Under Assumption~\ref{ass:supp_plain},
\begin{equation}
 \|G_{m,k}^{\mathrm{pl}}(\theta)-G_m^\star(\theta)\|
 \leq
 \beta_{m,k}+L_z^mD_k^m
 =
 b_{m,k}^{\mathrm{pl}}.
 \label{eq:supp_plain_mismatch}
\end{equation}
\end{lemma}

\begin{proof}
Add and subtract \(\mathbb E_{\rho_k}g_m\). The field-gap term is at most
\(\beta_{m,k}\). For any unit vector \(u\),
\(z\mapsto\langle u,g_m(z;\theta)\rangle\) is
\(L_z^m\)-Lipschitz, so Kantorovich--Rubinstein duality bounds the remaining
expectation difference by
\(L_z^mW_1(\rho_k,\rho_m^\star)\leq L_z^mD_k^m\). Take the supremum over
\(u\).
\end{proof}

\begin{proof}[Certificate part of Proposition~\ref{prop:plain_profile}]
At \(\theta_m^0\), decompose the error exactly as
\[
 \widehat\Delta^{\mathrm{loc}}_{m,k}-\Delta_m^\star
 =
 e_{\mathrm{drift}}+e_{\mathrm{samp}}+e_{\mathrm{bias}},
\]
where
\[
 \begin{split}
 e_{\mathrm{drift}}
 &=
 \widehat\Delta^{\mathrm{loc}}_{m,k}
 -\widehat G_{m,k}(\theta_m^0),\\
 e_{\mathrm{samp}}
 &=
 \widehat G_{m,k}(\theta_m^0)
 -G_{m,k}^{\mathrm{pl}}(\theta_m^0),\\
 e_{\mathrm{bias}}
 &=
 G_{m,k}^{\mathrm{pl}}(\theta_m^0)
 -G_m^\star(\theta_m^0).
 \end{split}
\]
Lemma~\ref{lem:supp_plain_mismatch} gives
\(\|e_{\mathrm{bias}}\|\leq b_{m,k}^{\mathrm{pl}}\), and independence gives
\(\mathbb E\|e_{\mathrm{samp}}\|^2\leq\sigma_{m,k}^2/N_k\).

Lemma~\ref{lem:supp_drift} and
\begin{equation*}
\begin{aligned}
 \mathbb E\|\widehat G_{m,k}(\theta_m^0)\|^2
 &\leq
 \frac{\sigma_{m,k}^2}{N_k}
 +\|G_{m,k}^{\mathrm{pl}}(\theta_m^0)\|^2\\
 &\leq
 \frac{\sigma_{m,k}^2}{N_k}
 +(b_{m,k}^{\mathrm{pl}}+\nu_m)^2
\end{aligned}
\end{equation*}
imply
\[
 \mathbb E\|e_{\mathrm{drift}}\|^2
 \leq
 c_d(\eta_kE_k)^2
 \left[
 \frac{\sigma_{m,k}^2}{N_k}
 +(b_{m,k}^{\mathrm{pl}}+\nu_m)^2
 \right].
\]
By Eq.~\eqref{eq:supp_stability_budget}, the first term inside this drift
bound is at most
\(c_{\mathrm{stab}}^2e^{2c_{\mathrm{stab}}}
\sigma_{m,k}^2/N_k\). Combining the three components with
\(\|a+b+c\|^2\leq3(\|a\|^2+\|b\|^2+\|c\|^2)\), and using
Eq.~\eqref{eq:supp_constants}, yields
\[
 h_{m,k}
 \leq
 3(b_{m,k}^{\mathrm{pl}})^2
 +3\frac{V_{m,k}^{\mathrm{pl}}}{N_k}
 +3c_d(\eta_kE_k)^2
 (b_{m,k}^{\mathrm{pl}}+\nu_m)^2.
\]
Allowing any client-independent \(C_b\geq1\) gives
Eq.~\eqref{eq:plain_profile}.
\end{proof}

The actor-side \(D_k^\pi\) records the practical-target uncertainty
\(\zeta_Q\). If that uncertainty has already been absorbed into the
field-gap constant \(\beta_{\pi,k}\), one sets \(\zeta_Q=0\) here so the
same approximation error is not counted twice.

\section{Projective Calibration and Certificate Recovery}
\label{app:calibration_proof}

\subsection{Certificate weighting across modules}

\begin{corollary}[Inverse-certificate weighting]
\label{thm:one_vector_criterion}
For the certificate risk
\begin{equation}
 R_m^{\mathcal B}(w)
 =
 \sum_kw_k^2\mathcal B_{m,k},
 \label{eq:module_risk}
\end{equation}
the minimizer is
\begin{equation}
 w_{m,k}^\star(\mathcal B_m)
 =
 \frac{\mathcal B_{m,k}^{-1}}
 {\sum_j\mathcal B_{m,j}^{-1}},
 \label{eq:inverse_solution}
\end{equation}
and one certificate vector is optimal for both modules iff
\(\mathcal B_Q\propto\mathcal B_\pi\).
\end{corollary}
This is the intrinsic diagonal result applied to a certificate; its accuracy
for the true client values is governed by
Proposition~\ref{thm:calibration}, rather than by absolute tightness.

\paragraph{Which heterogeneity separates the modules.}
Corollary~\ref{thm:one_vector_criterion} makes the decision depend only on the
ratio \(\mathcal B_{Q,k}/\mathcal B_{\pi,k}\), and \eqref{eq:plain_profile}
shows how the module index enters it. The client index appears through the
target mismatch \(D_k^m\), the field gap \(\beta_{m,k}\), the stochastic
factor \(V^{\mathrm{pl}}_{m,k}\), and the sample count \(N_k\). Purely
volumetric heterogeneity can therefore separate the modules. Writing
\(\mathcal B_{m,k}=A_m+C_m/N_k\) when only \(N_k\) varies, the ratio
\begin{equation}
 \frac{\mathcal B_{Q,k}}{\mathcal B_{\pi,k}}
 =\frac{A_Q+C_Q/N_k}{A_\pi+C_\pi/N_k}
 \label{eq:size_only_ratio}
\end{equation}
is constant in \(k\), and hence \(\chi=0\) with one shared vector exactly
optimal, if and only if \(A_QC_\pi=A_\pi C_Q\). The argument \(N_k\) is module-agnostic
but its \emph{coefficients} are not, so volumetric heterogeneity is filtered
through module-dependent constants and generically survives. Exact shared
optimality still requires proportional certificate profiles.

\subsection{Calibration and finite-sample recovery}

\begin{assumption}[Term-wise projective calibration]
\label{ass:calibration}
The certificate decomposition \(\mathcal B_{m,k}=\sum_{j\leq J}T_{j,k}\)
represents the intrinsic risk term by term,
\(h_{m,k}=\sum_j\theta_{j,k}T_{j,k}\), with client-uniform ranges
\(\theta_{j,k}\in[\underline\theta_j,\bar\theta_j]\subset(0,1]\).
\end{assumption}

Proposition~\ref{prop:plain_profile} supplies only the one-sided bound
\(h_{m,k}\leq\mathcal B_{m,k}\) from
\(\|a+b+c\|^2\leq3(\|a\|^2+\|b\|^2+\|c\|^2)\); it does not imply
Assumption~\ref{ass:calibration}. Matching term-wise lower bounds would be
needed, whereas componentwise attainment establishes only that each term is
tight in some regime. The recovery guarantee therefore conditions on a
\emph{projectively calibrated} trajectory certificate.

\paragraph{One-sided validity can reverse the ranking.}
Take \(h=(1,10)\) and a valid upper certificate
\(\mathcal B=(100,20)\geq h\) coordinatewise. Then
\[
 w^\star(h)=\left(\frac{10}{11},\frac1{11}\right),
 \qquad
 w^\star(\mathcal B)=\left(\frac16,\frac56\right).
\]
The intrinsic rule prefers client \(1\), whereas inverse-certificate weighting
prefers client \(2\), despite one-sided validity. Here
\(d_{\mathrm{rel}}(\mathcal B,h)=\log 50\): absolute upper-bounding alone does
not control the relative geometry that determines the weights.

\begin{theorem}[Finite-sample recovery of target-relative weighting]
\label{thm:recovery}
Write \(\mathcal B_{m,k}=\sum_{j\leq J}T_{j,k}\) and let
\(\mathcal B_{\min}=\min_k\mathcal B_{m,k}>0\).
\emph{(i) Reduction to component accuracy.} Suppose the estimated components
satisfy \(|\widehat T_{j,k}-T_{j,k}|\leq r_{j,k}\) for all \(j,k\), and put
\(r=\max_{j,k}r_{j,k}\) with \(Jr<\mathcal B_{\min}\). Then
\begin{equation}
 \eps_N
 \;\leq\;
 \frac{2Jr}{\mathcal B_{\min}-Jr} .
 \label{eq:recovery_eps}
\end{equation}
This is Lemma~\ref{lem:projective}\emph{(iii)} at
\(\epsilon=Jr\), \(a_{\min}=\mathcal B_{\min}\), and is a deterministic
implication: it needs no independence across clients, which matters because
the certificates share the estimated targets and are therefore \emph{not}
independent.
\emph{(ii) Calibration.} Under Assumption~\ref{ass:calibration},
\(\tau_m\leq\log\big(\max_j\bar\theta_j/\min_j\underline\theta_j\big)\); and
if a single term carries a fraction at least \(1-\eta\) of
\(\mathcal B_{m,k}\) for every \(k\), then
\(\tau_m\leq\log(\bar\theta_1/\underline\theta_1)+O(\eta)\), where the
domination fractions \(T_{j,k}/\mathcal B_{m,k}\) \emph{are} computed
alongside the certificate.
\emph{(iii) Consequence.}
\(\|\widehat w_m-w_m^\star\|_1\leq e^{\eps_N+\tau_m}-1\), and since the
intrinsic optimum is interior with diagonal risk the aggregation excess is
exactly \(\|\widehat w_m-w_m^\star\|_{D_m}^2\), hence at most
\(\max_kh_{m,k}\big(e^{\eps_N+\tau_m}-1\big)^2\).
\end{theorem}

\begin{corollary}[Tabular rate]
\label{cor:tabular_rate}
Suppose \(|\mathcal X|<\infty\), each component is \(L\)-Lipschitz in the
client's empirical occupancy under \(\|\cdot\|_1\), and the per-sample noise
scales are estimated at the same accuracy. Then with probability
\(1-\delta\),
\begin{equation}
 \eps_N
 \;=\;
 O\!\left(\sqrt{\frac{|\mathcal X|+\log(K/\delta)}{N_{\min}}}\right),
 \qquad N_{\min}=\min_kN_k ,
 \label{eq:supp_tabular_rate}
\end{equation}
the union bound running over the \(K\) \emph{independent} per-client
occupancy estimates, of which the shared targets are a deterministic
function.
\end{corollary}

Separating the two is deliberate: \eqref{eq:supp_tabular_rate} is not a universal
\(N^{-1/2}\), since the certificate contains a Wasserstein mismatch whose
empirical convergence is \(N^{-1/2}\) on a finite space with the discrete
metric but degrades with dimension on a general one. Stating
\eqref{eq:recovery_eps} in terms of whatever accuracy the components admit
keeps the bridge intact where that last step is unavailable.

\subsection{Proofs, pairwise ranking, and practical stabilization}
\label{app:recovery}

\begin{proof}[Proof of Theorem~\ref{thm:recovery}]
Eq.~\eqref{eq:two_sources} is
Lemma~\ref{lem:projective}\emph{(iv)} at
\(\widehat{\mathcal B}_m,\mathcal B_m,h_m\); it vanishes exactly on rays, so a
common inflation contributes nothing.

\emph{(i).} This step is deterministic. Write
\(\widehat{\mathcal B}_{m,k}=\sum_j\widehat T_{j,k}\), so
\(\|\widehat{\mathcal B}_m-\mathcal B_m\|_\infty\leq\max_k\sum_jr_{j,k}
\leq Jr<\mathcal B_{\min}\), and Lemma~\ref{lem:projective}\emph{(iii)} at
\(a=\mathcal B_m\), \(\epsilon=Jr\) gives Eq.~\eqref{eq:recovery_eps}.
No probabilistic hypothesis is used, and in particular no independence across
clients: this matters here, because the certificates share the estimated
targets \(\widehat\rho_G\) and \(\widehat\rho_\pi^\star\) and are therefore
dependent, so a union bound over ``\(K\) independent client certificates''
would not be available.

\emph{(ii).} With \(\mathcal B_{m,k}=\sum_jT_{j,k}\) and
\(h_{m,k}=\sum_j\theta_{j,k}T_{j,k}\), the tightness
\(t_{m,k}=\sum_j\theta_{j,k}T_{j,k}/\sum_jT_{j,k}\) is a convex combination of
the \(\theta_{j,k}\) with weights \(T_{j,k}/\mathcal B_{m,k}\). Hence
\(t_{m,k}\in[\min_j\underline\theta_j,\max_j\bar\theta_j]\) for every \(k\),
and \(\tau_m=\operatorname{osc}_k\log t_{m,k}\) is at most the logarithm of
the ratio of these extremes. If moreover
\(T_{1,k}/\mathcal B_{m,k}\geq1-\eta\) for all \(k\), the convex combination
puts weight at least \(1-\eta\) on \(\theta_{1,k}\), so
\(t_{m,k}\in[(1-\eta)\underline\theta_1,\ \bar\theta_1+\eta\max_j\bar\theta_j]\)
and \(\tau_m\leq\log(\bar\theta_1/\underline\theta_1)+O(\eta)\). The domination fraction \(T_{1,k}/\mathcal B_{m,k}\) is computed by the server
along with the certificate, so \emph{that} input requires no knowledge of
\(h_m\). The ranges \(\underline\theta_j,\bar\theta_j\), by contrast, are
supplied by Assumption~\ref{ass:calibration} and are \emph{not} derived here.
Appendix~\ref{app:plain_proof} proves only the one-sided
\(h_{m,k}\leq\mathcal B_{m,k}\), via
\(\|a+b+c\|^2\leq3(\|a\|^2+\|b\|^2+\|c\|^2)\); its componentwise examples show
each term is attained in some regime, which does not give client-uniform
two-sided ratios. Deriving Assumption~\ref{ass:calibration} from the standing
FORL conditions would require matching term-wise lower bounds and is open.

\emph{(iii).} Combining \eqref{eq:two_sources} with
Proposition~\ref{thm:calibration} gives the \(\ell_1\) bound. On \(\mathcal F\)
the risk is \(R_m^{\mathrm{full}}(w)=w^\top D_mw\) with \(D_m=\diag(h_m)\) and
the minimizer is interior, so for any \(w\in\simplex\) the first-order term
vanishes on \(\{\mathbf1^\top u=0\}\) and
\(R_m^{\mathrm{full}}(w)-R_m^{\mathrm{full}}(w_m^\star)
=\|w-w_m^\star\|_{D_m}^2\) exactly; bounding \(D_m\) by \(\max_kh_{m,k}\) and
\(\|\cdot\|_2\) by \(\|\cdot\|_1\) gives the stated form.
\end{proof}

\begin{proof}[Proof of Corollary~\ref{cor:tabular_rate}]
On a finite space the
empirical occupancy satisfies, with probability \(1-\delta'\),
\(\|\widehat\rho_k-\rho_k\|_1\leq\sqrt{(|\mathcal X|-1)/N_k}
+\sqrt{2\log(1/\delta')/N_k}\), by bounded differences applied to
\(\rho\mapsto\|\widehat\rho-\rho\|_1\) together with the standard bound on its
mean. An \(L\)-Lipschitz component therefore obeys
\(r_{j,k}=O\big(L\sqrt{(|\mathcal X|+\log(1/\delta'))/N_k}\big)\). Taking
\(\delta'=\delta/K\) and a union bound over the \(K\) clients gives
\eqref{eq:supp_tabular_rate}; the union bound is legitimate because it ranges over
the \(K\) \emph{independent} occupancy estimates, and
\(\widehat\rho_G=\tfrac1K\sum_k\widehat\rho_k\) together with
\(\widehat\rho_\pi^\star\) are deterministic functions of them, so their
dependence is already accounted for. Substituting into
\eqref{eq:recovery_eps} completes the corollary.
\end{proof}

The tabular rate depends on two features of the finite-space model. First, the
certificate contains the mismatch
\(D_k^m=W_1(\rho_k,\rho_m^\star)+\cdots\), and the \(N^{-1/2}\) behaviour of
its plug-in estimate is a property of the \emph{finite} space with the
discrete metric, where \(W_1\) coincides with total variation. On a general
metric space the empirical Wasserstein distance converges at a
dimension-dependent rate, and \eqref{eq:supp_tabular_rate} does not survive; what
does survive is \eqref{eq:recovery_eps}. Second, the factor
\(\sqrt{|\mathcal X|}\) is a space-complexity cost and is not absorbed into
\(\log K\).

\begin{proposition}[Pairwise certificate ranking]
\label{app_prop:pairwise_stmt}
Write \(\Delta h=\log h_{m,i}-\log h_{m,j}\) and
\(\Delta t=\log t_{m,i}-\log t_{m,j}\) with
\(t_{m,k}=h_{m,k}/\widehat{\mathcal B}_{m,k}\). The certificate orders clients
\(i,j\) as \(h_m\) does if and only if \(\Delta h(\Delta h-\Delta t)>0\); the
condition \(|\Delta t|<|\Delta h|\) is sufficient.
\end{proposition}

\begin{proof}
Since \(\widehat{\mathcal B}_{m,k}=h_{m,k}/t_{m,k}\),
\(\log\widehat{\mathcal B}_{m,i}-\log\widehat{\mathcal B}_{m,j}
=\Delta h-\Delta t\). The certificate orders \(i,j\) as \(h_m\) does iff these
two differences have the same sign, i.e.\ iff
\(\Delta h(\Delta h-\Delta t)>0\); and \(|\Delta t|<|\Delta h|\) implies it.
\end{proof}

\begin{remark}[Pairwise versus global ranking conditions]
\label{rem:global_margin_too_crude}
A global sufficient condition asks that \(d_{\mathrm{rel}}\) fall below the
smallest pairwise separation
\(\gamma_m=\min_{i\neq j}|\log h_{m,i}-\log h_{m,j}|\), which would give
ranking recovery in one line. This condition is correct but vacuous in the
evaluation regime because it compares a global oscillation with a minimum
pairwise gap. In the evaluation of
Section~\ref{sec:experiments} the measured values are
\(d_{\mathrm{rel}}\approx1.07\) and \(1.19\) (critic, bound and plug-in) and
\(0.87\) and \(0.98\) (actor), against \(\gamma_Q=0.017\) and
\(\gamma_\pi=0.045\). The global condition is violated by factors of \(25\) to
\(60\), while the realized rank correlations are \(0.952/0.976\) and
\(0.976/1.000\). Almost
every pair is ordered correctly precisely because \(\Delta t\) is small for
\emph{that pair}, not because the global oscillation is small.
Proposition~\ref{app_prop:pairwise_stmt} uses the pairwise quantity and is exact:
in all four cells it predicts the realized inverted pairs, namely
\(\{(4,7),(5,6)\}\) and \(\{(5,7)\}\) for the critic bound and plug-in and
\(\{(5,7)\}\) and \(\varnothing\) for the actor, respectively.
\end{remark}

\begin{proof}[Calibration part of Proposition~\ref{thm:calibration}]
This is Lemma~\ref{lem:projective} read at \(a=h_m\),
\(\widehat a=\mathcal B_m\), for which \(t_k=a_k/\widehat a_k\) is exactly the
tightness profile \(t_{m,k}=h_{m,k}/\mathcal B_{m,k}\): part \emph{(i)} is
the coordinatewise identity
\begin{equation}
 \begin{gathered}
 w_{m,k}^\star(\mathcal B_m)-w_{m,k}^\star(h_m)
 =w_{m,k}^\star(h_m)\frac{t_{m,k}-\bar t_m}{\bar t_m},\\
 \bar t_m=\sum_kw_{m,k}^\star(h_m)t_{m,k},
 \end{gathered}
 \label{eq:supp_calibration_identity}
\end{equation}
and part \emph{(ii)} is Eq.~\eqref{eq:cert_weight}. No use is made of
\(\mathcal B_m\geq h_m\): one-sidedness of the certificate does not affect the
weights. If \(t_{m}\) is constant the identity gives exact equality of the
weights even when the certificate is uniformly loose.
\end{proof}

\begin{proof}[Proof of Corollary~\ref{thm:one_vector_criterion}]
For positive coefficients \(\mathcal B_{m,k}\), strict convexity and
Lagrange stationarity give
\[
 w_{m,k}^\star(\mathcal B_m)
 =
 \frac{\mathcal B_{m,k}^{-1}}
 {\sum_j\mathcal B_{m,j}^{-1}}.
\]
The two normalized reciprocal vectors coincide iff their unnormalized
vectors are positive scalar multiples, which is equivalent to
\(\mathcal B_Q\propto\mathcal B_\pi\).
\end{proof}

Projective calibration is the relevant criterion because
\[
 w^\star(c\mathcal B_m)=w^\star(\mathcal B_m)
 \quad\text{for every }c>0.
\]
Absolute looseness and aggregation usefulness are therefore different
questions. Section~\ref{app:experimental_details} measures the latter directly.

\paragraph{Practical weighting.}
With a plug-in certificate \(\widehat{\mathcal B}_m\), the server uses
\begin{equation}
 \begin{aligned}
 \widetilde w_{m,k}
 &\propto
 (\widehat{\mathcal B}_{m,k}+\varepsilon_w)^{-1},\\
 w_m
 &\leftarrow
 (1-\alpha_m)\widetilde w_m+\alpha_mw_m^{\mathrm{prev}},
 \end{aligned}
 \label{eq:trmw_rule}
\end{equation}
with a floor \(\varepsilon_w>0\) against a near-zero certificate and an
optional smoothing factor \(\alpha_m\in[0,1)\). Neither is innocuous: the
floor preserves the instantaneous ordering, being a monotone shift, but
changes the projective geometry and hence the weights, while smoothing mixes
in a previous round's vector and need not preserve even the ordering. Both are
stabilization heuristics; \(\varepsilon_w=\alpha_m=0\) recovers the rule the
theory describes. Critic and actor updates are aggregated separately. The
theory assumes the server can evaluate the certificate statistics, not that it
receives raw trajectories; communication-efficient or private estimation of
those summaries requires an additional mechanism, particularly when a
high-dimensional occupancy estimate would be costly to transmit.

\section{Controlled Tabular Construction}
\label{app:construction}

The plain-protocol experiment uses a six-point sample space and eight clients.
Their occupancies are the rows of
\[
\begin{pmatrix}
.25&.20&.20&.15&.12&.08\\
.02&.03&.05&.10&.30&.50\\
.40&.30&.15&.08&.05&.02\\
1/6&1/6&1/6&1/6&1/6&1/6\\
.10&.15&.25&.25&.15&.10\\
.05&.05&.10&.20&.35&.25\\
.30&.25&.20&.15&.07&.03\\
.15&.10&.10&.15&.20&.30
\end{pmatrix}.
\]
The critic target is their uniform mixture. The actor target is the
normalized exponential tilt of that mixture by
\[
 A^\star=(-1,-.5,0,.5,1.2,2).
\]
The per-sample regression field is
\[
 g_{m,k}(z;\theta)
 =
 [\theta_z-y_{m,k}(z)-\epsilon_{m,k}]e_z,
\]
with zero-mean Gaussian observation noise. Client response shifts and noise
scales are fixed before any held-out evaluation. Every run uses
\[
 N_k=200,\qquad \eta_k=0.05,\qquad E_k=5.
\]

\paragraph{Practical plug-in certificate.}
The evaluated rule is not \(\mathcal B^{\mathrm{pl}}_{m,k}\) itself but the
empirical analogue of the three components that
Eq.~\eqref{eq:plain_profile} organizes, with the common inflation constants
\(3C_b,3,3c_d\) dropped. Proposition~\ref{thm:calibration} permits this
because those constants are client-independent and cancel from the induced
weights. Concretely, client \(k\) draws its own
\(N_k\) samples, forms the empirical occupancy \(\widehat\rho_k\) (clipped
below at \(10^{-6}\) and renormalized) and the empirical noise scale
\(\widehat\sigma_{m,k}\), and the server forms
\(\widehat\rho_G=\tfrac1K\sum_k\widehat\rho_k\) and
\(\widehat\rho_\pi^\star\propto\widehat\rho_Ge^{A^\star}\). Writing
\(\widehat G_{m,k}=\mathbb E_{\widehat\rho_k}[g_{m,k}]\) and
\(\widehat G_m^\star=\mathbb E_{\widehat t_m}[g_m]\) for the corresponding
plug-in means,
\begin{equation}
 \begin{split}
 \widehat{\mathcal B}_{m,k}
 ={}&\underbrace{\|\widehat G_{m,k}-\widehat G_m^\star\|^2}_{\text{bias}}
 +\underbrace{\frac{\widehat{\mathrm{Var}}_{\widehat\rho_k}(g_{m,k})
 +\widehat\sigma_{m,k}^2}{N_k}}_{\text{sampling}}\\
 &+\underbrace{\Big\|\tfrac{\theta^0-\theta^{E}}{\eta_kE_k}
 -\widehat G_{m,k}\Big\|^2}_{\text{drift}},
 \end{split}
 \label{eq:supp_plugin}
\end{equation}
where \(\theta^E\) is the client's own \(E_k\)-step local iterate on its own
sample. Every input to the rule is client-local; held-out errors and other
clients' raw data do not enter.

The held-out intrinsic error is computed by a disjoint route: \(400\) fresh
local-SGD replays estimate
\(h_{m,k}=\mathbb E\|\widehat\Delta^{\mathrm{loc}}_{m,k}-\Delta_m^\star\|^2\)
against the closed-form \(\Delta_m^\star\) at the same reference point.
Held-out errors never enter \eqref{eq:supp_plugin}, so the reported rank
correlations test calibration on disjoint data.

Equation~\eqref{eq:supp_plugin} inherits the \emph{structure} of the
certificate but not its constants, so it is not an upper bound on \(h_{m,k}\).
The analytic upper-bound certificate
\(\mathcal B^{\mathrm{pl}}_{m,k}\) is also computed in the released script,
holds for every client and module, and inflates the magnitudes by a median
factor \(201\) (critic) and \(156\) (actor). Its rank correlations against the
held-out errors are \(0.952\) and \(0.976\), against \(0.976\) and \(1.000\)
for \eqref{eq:supp_plugin}. The nonuniform part of the inflation lowers rank
correlation by only a few hundredths despite two orders of magnitude of
absolute looseness, motivating the projective criterion
\(d_{\mathrm{rel}}\). Both certificate choices leave the reported
decoupled-versus-shared gap unchanged because the oracle shared vector is
computed from the measured \(H_Q+H_\pi\), independently of either certificate.

\section{Parameter Sweeps Against the Theorems}
\label{app:sweeps}

The main text reports single operating points. This section sweeps each
theorem's parameters across their stated ranges. All four figures are
deterministic given the reported seeds.

\subsection{Finite-sample recovery}

\begin{figure*}[!t]
\centering
\includegraphics[width=\textwidth]{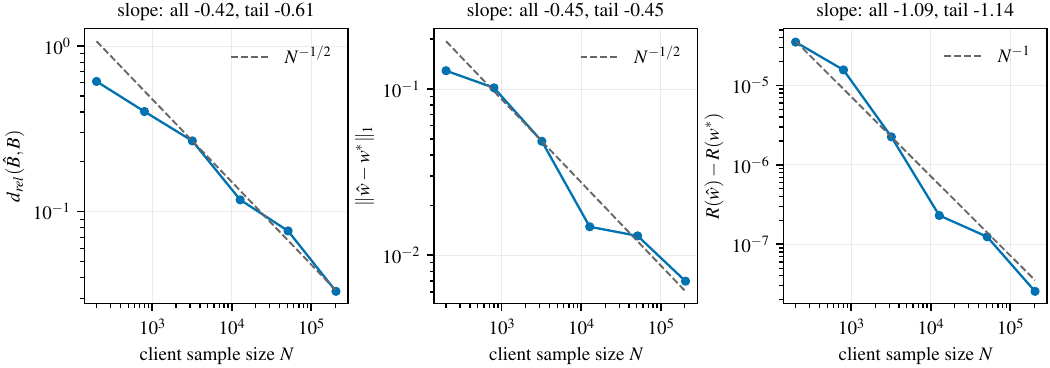}
\caption{Finite-sample recovery, medians over \(12\) seeds.
Left: estimation distortion, whose decay steepens towards the \(N^{-1/2}\)
upper rate once the sampling scale drops below the population bias scales. Middle: weight error.
Right: aggregation excess, following \(N^{-1}\) as the quadratic geometry of
Theorem~\ref{thm:recovery} predicts.}
\label{fig:S1}
\end{figure*}

Figure~\ref{fig:S1} sweeps the client sample size
\(N\in\{200,\ldots,204800\}\) on the eight-client construction, reporting
medians over \(12\) seeds of the estimation distortion
\(d_{\mathrm{rel}}(\widehat{\mathcal B},\mathcal B)\), the weight error, and
the realized aggregation excess.

The sweep supplies two consistency checks. Theorem~\ref{thm:recovery} is an
\emph{upper} rate bound and does not prescribe a fitted regression slope. The
excess follows \(N^{-1.04}\) over the whole range, consistent with
the quadratic geometry of Theorem~\ref{thm:recovery}\emph{(iii)}: the risk is exactly
\(\|\widehat w-w^\star\|_{D_m}^2\) at an interior optimum, so a weight error
of order \(N^{-1/2}\) costs order \(N^{-1}\). The distortion
\(d_{\mathrm{rel}}\) fits \(N^{-0.42}\) across the sweep and \(N^{-0.61}\) on
the last decade. The slower small-\(N\) decay is consistent with the
nondegeneracy condition in Theorem~\ref{thm:recovery}\emph{(i)}, which assumes
the certificate components are bounded below by client-independent constants;
the bias component is \(\|b_k+\delta\|^2\) with \(\|\delta\|\asymp N^{-1/2}\),
so the hypothesis binds only once \(N^{-1/2}\) falls below every
\(\|b_k\|\). In this construction \(\|b_k\|\) ranges over \([0.011,0.327]\), so at
\(N=200\) the sampling fluctuation is comparable to or larger than the
population bias scale for three of the eight clients, for one at \(N=1600\),
and for none by \(N=25600\), which is the range over which the fitted slope
steepens towards \(-1/2\). This comparison locates the regime in which the
nondegeneracy hypothesis is plausible and the observed decay matches the
theorem's rate.

\subsection{Scaling of the shared-vector price}

\begin{figure}[!t]
\centering
\includegraphics[width=\columnwidth]{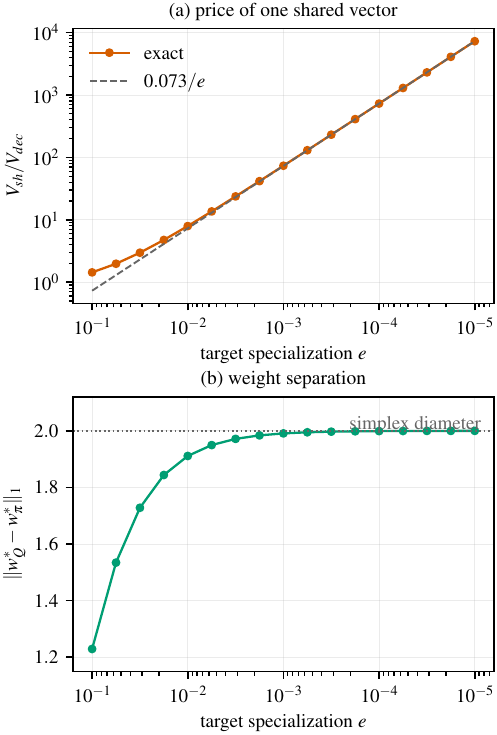}
\caption{Shared-vector price and weight separation against target
specialization \(e\) (axes reversed so specialization increases rightward).
The price tracks \(0.073/e\) across four decades while the two module optima
migrate to opposite simplex vertices.}
\label{fig:S2}
\end{figure}

Figure~\ref{fig:S2} sweeps the specialization parameter \(e\) of the family
\eqref{eq:supp_k3_witness} over four decades. The ratio
\(V_{\mathrm{sh}}/V_{\mathrm{dec}}\) tracks \(0.073/e\) across the whole
range, from \(1.43\) at \(e=10^{-1}\) to \(7288\) at \(e=10^{-5}\),
matching the \(1/e\) scaling of
Theorem~\ref{thm:minimax_separation}\emph{(i)} across the full range. The
companion panel shows the mechanism:
\(\|w_Q^\star-w_\pi^\star\|_1\) rises to the simplex diameter \(2\), so the
two module optima migrate to opposite vertices as target specialization
sharpens. Together, the panels trace the mechanism: specialization raises
weight separation and therefore the price of one shared vector.

\subsection{Robustness to cross-client correlation}

\begin{figure}[!t]
\centering
\includegraphics[width=\columnwidth]{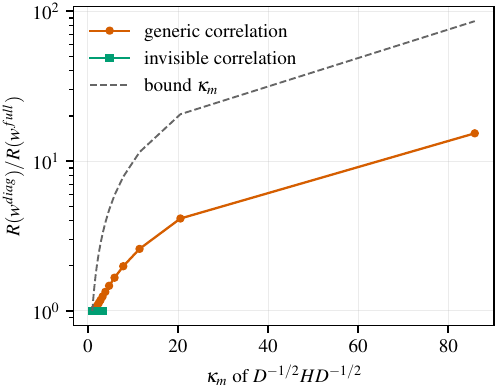}
\caption{Diagonal-rule risk ratio against \(\kappa_m\) for generic versus
invisible correlation of equal Frobenius norm. The invisible direction costs
nothing at any strength.}
\label{fig:S3}
\end{figure}

Proposition~\ref{thm:transfer} bounds the diagonal rule's loss by \(\kappa_m\),
and Proposition~\ref{app_prop:invisible_stmt} says correlation acts only
through \(EM^{-1}\mathbf1\). Figure~\ref{fig:S3} separates the two by
sweeping \(H=D+\lambda E\) for two residuals of equal Frobenius norm: a
generic symmetric \(E\), and one built from \(zz^\top\) with
\(z\perp D^{-1}\mathbf1\).

The two residual directions have qualitatively different effects. Along the
generic direction the diagonal rule degrades as \(\kappa_m\) grows, reaching a risk
ratio of \(15.3\) at \(\kappa_m=85.9\), and stays below the \(\kappa_m\)
bound throughout. Along the invisible direction the ratio is
\(1.0000\) at every \(\lambda\), despite \(\kappa_m\) reaching \(3.36\).
Thus \(\kappa_m\) alone does not determine the aggregation cost; the residual
direction also matters.

\subsection{The recovery chain, end to end}
\label{app:chain_numbers}

Figure~\ref{fig:S4} compares the two certificates' projective shapes.
Table~\ref{tab:chain} completes the recovery chain of
Theorem~\ref{thm:recovery} by reporting
\(d_{\mathrm{rel}}\), the weight error against the full-risk optimum, and the
realized excess, for both the practical plug-in and the analytic upper-bound
\(\mathcal B^{\mathrm{pl}}\).

\begin{table}[!t]
\centering\small
\setlength{\tabcolsep}{3.5pt}
\begin{tabular}{@{}llccc@{}}
\toprule
& certificate & \(d_{\mathrm{rel}}\) & \(\|w-w^{\mathrm{full}}\|_1\)
& excess \\
\midrule
critic & practical plug-in & \(1.189\) & \(0.451\) & \(2.37\times10^{-4}\)\\
critic & analytic bound    & \(1.069\) & \(0.282\) & \(4.92\times10^{-5}\)\\
actor  & practical plug-in & \(0.981\) & \(0.347\) & \(3.31\times10^{-3}\)\\
actor  & analytic bound    & \(0.871\) & \(0.891\) & \(1.23\times10^{-2}\)\\
\bottomrule
\end{tabular}
\caption{Projective distortion, full-risk weight error, and realized excess.
The excess is measured against \(\min_ww^\top H_mw\); outside
\(\mathcal F\), a diagonal-optimum comparison need not be nonnegative.}
\label{tab:chain}
\end{table}

Aggregating the two modules, the joint risks are \(4.15\times10^{-3}\)
(oracle decoupled), \(7.70\times10^{-3}\) for the plug-in rule
(\(1.85\times\)), \(1.65\times10^{-2}\) for the analytic-bound certificate
(\(3.97\times\)), and \(3.86\times10^{-2}\) for the best possible shared
vector (\(9.30\times\)). Despite two orders of magnitude of absolute
looseness, the analytic-bound certificate remains well below the best shared
rule, illustrating the projective criterion. The \(\ell_1\) bound
\(e^{d_{\mathrm{rel}}}-1\) is
between \(1.39\) and \(2.28\) here and so is not binding at this
\(d_{\mathrm{rel}}\); it becomes informative in the small-distortion regime
swept in Figure~\ref{fig:S1}.

\subsection{Looseness versus projective accuracy}

\begin{figure}[!t]
\centering
\includegraphics[width=\columnwidth]{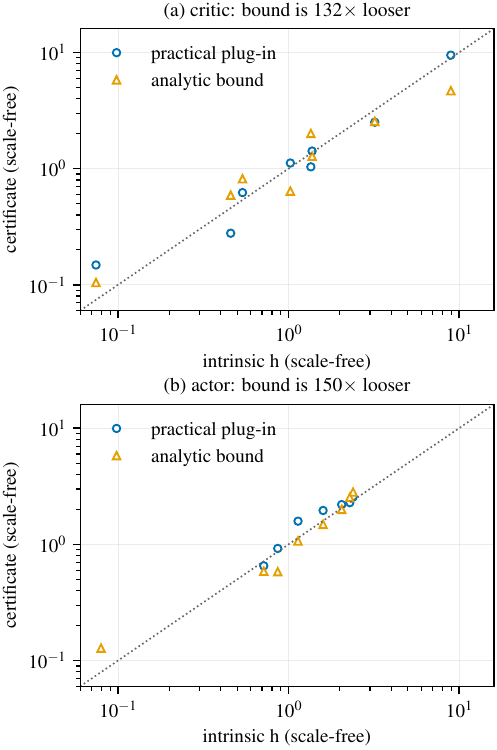}
\caption{Scale-free certificate geometry after geometric-mean normalization.
Median absolute looseness of \(201\times\) (critic) and \(156\times\) (actor)
still leaves the relative geometry close to the diagonal.}
\label{fig:S4}
\end{figure}

Figure~\ref{fig:S4} plots both certificates against the intrinsic \(h_m\)
after dividing each by its geometric mean to remove the common factor to which
aggregation is invariant. The analytic bound
\(\mathcal B^{\mathrm{pl}}\) sits two orders of magnitude above \(h\) in
absolute terms yet lies close to the diagonal once rescaled. This proximity
shows directly that Proposition~\ref{thm:calibration} requires projective
geometry rather than absolute scale.

\section{Complete Held-Out Results}
\label{app:experimental_details}

\begin{figure*}[!t]
\centering
\includegraphics[width=\textwidth]{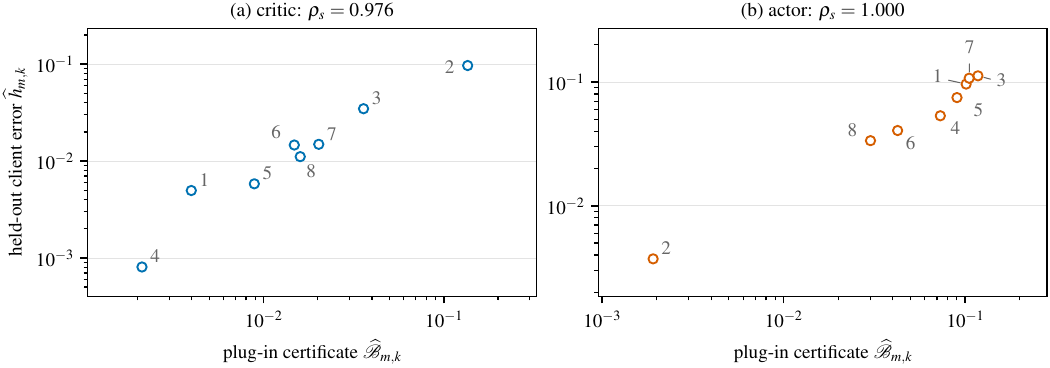}
\caption{Client-local plug-in certificates against held-out errors from
\(400\) independent protocol replays, \(K=8\). Held-out errors do not enter
the certificates; panel titles give Spearman correlations.}
\label{fig:S5}
\end{figure*}

Figure~\ref{fig:S5} gives critic/actor Spearman correlations
\(0.976/1.000\), bootstrap intervals
\([0.762,1.000]/[1.000,1.000]\), and Kendall coefficients
\(0.929/1.000\); top-client precision and exact-term Spearman are \(1.000\)
for both modules.

Joint measured errors are \(7.7012\times10^{-3}\) (decoupled plug-in),
\(3.8600\times10^{-2}\) (best shared full-risk oracle), and
\(5.0964\times10^{-2}\) (shared plug-in). The oracle-shared ratio is
\(5.0122\), or \(9.804/1.888=5.193\) under the scale-invariant
\eqref{eq:price}; its sum-minimizing vector reduces actor regret to \(7.589\)
by raising critic regret to \(24.347\). Because the shared oracle knows both
full second-moment matrices whereas the decoupled rule uses client-local
certificates, this isolates the one-vector constraint.

\subsection{End-to-End D4RL Shared-versus-Decoupled Diagnostics}
\label{app:d4rl_end_to_end}

This experiment has a different role from the one-round measurements above.
It asks whether replacing a method's shared actor--critic aggregation vector
with two module-specific vectors can change the learned policy in otherwise
matched end-to-end training. It is diagnostic evidence about the practical
aggregation interface, not a theorem consequence or a comprehensively tuned
benchmark.

\paragraph{Protocol.}
The archived experiments use \(K=5\) clients constructed from the D4RL MuJoCo
tasks \texttt{hopper-medium-v2}, \texttt{halfcheetah-medium-v2}, and
\texttt{walker2d-medium-v2}. Each participating client performs one local
training epoch per communication round, training runs for \(500\) rounds, and
results are averaged over five random seeds. Within each method family, the
shared variant applies one client-weight vector to both modules, whereas the
matched ``+ Decoupled Aggregation'' variant applies separate critic and actor
vectors. The archived record specifies the client count, tasks, local schedule,
round count, and seed count, but does not retain the optimizer family, network
architecture, exact evaluation cadence, or the complete algorithm used to
form every cross-environment client partition. We therefore do not infer those
implementation details.

\begin{figure*}[!t]
\centering
\begin{minipage}{0.48\textwidth}
  \centering
  \includegraphics[width=\linewidth]{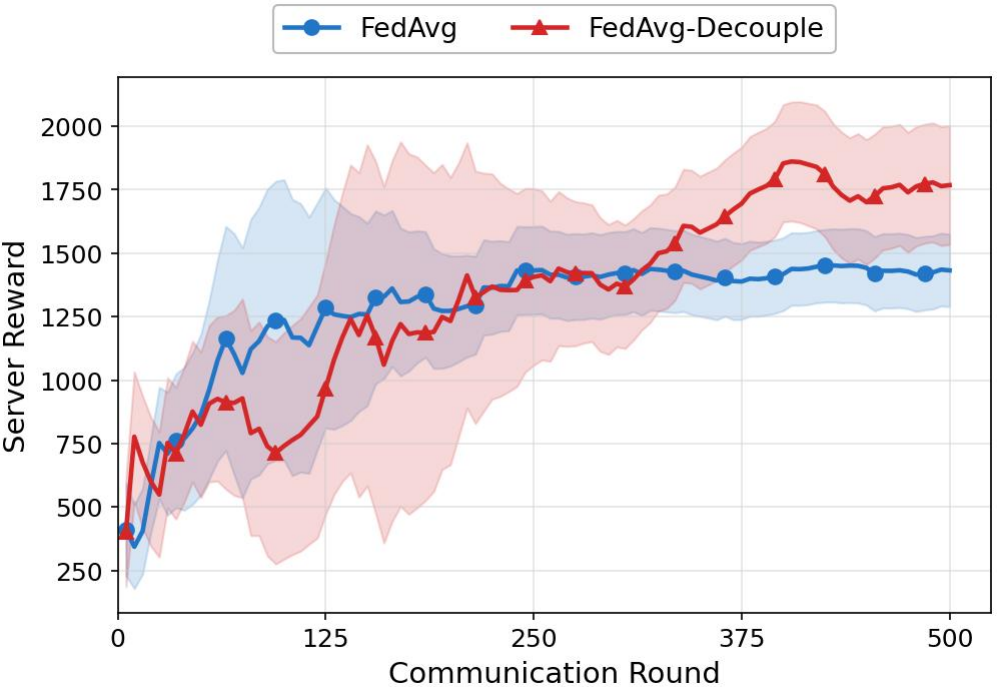}
  \vspace{-1mm}
  \centerline{\small (a) FedAvg}
\end{minipage}
\hfill
\begin{minipage}{0.48\textwidth}
  \centering
  \includegraphics[width=\linewidth]{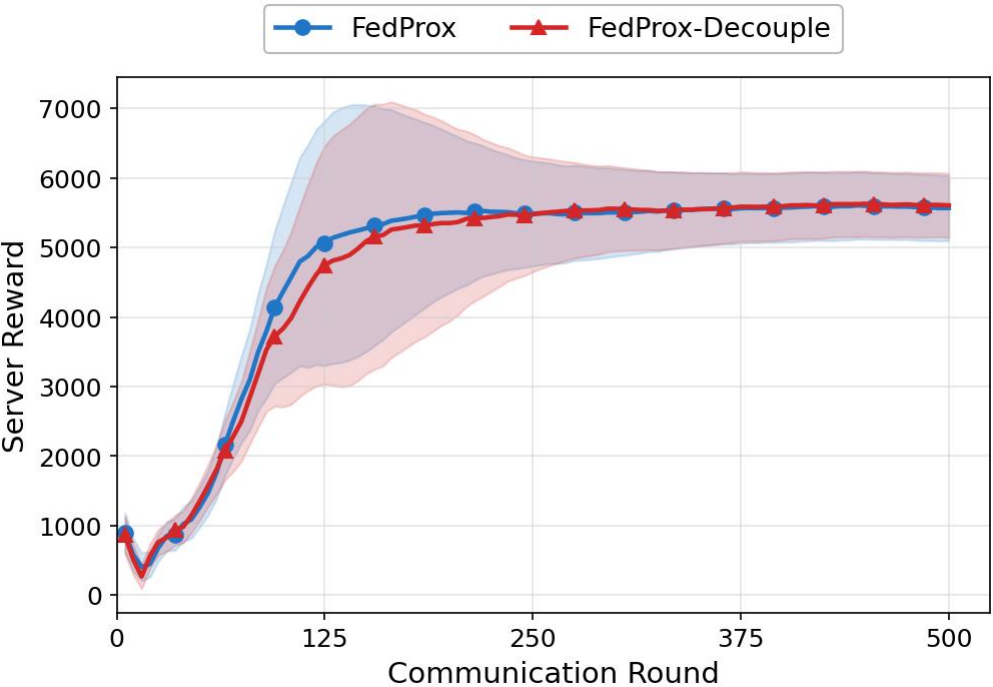}
  \vspace{-1mm}
  \centerline{\small (b) FedProx}
\end{minipage}

\vspace{2mm}

\begin{minipage}{0.48\textwidth}
  \centering
  \includegraphics[width=\linewidth]{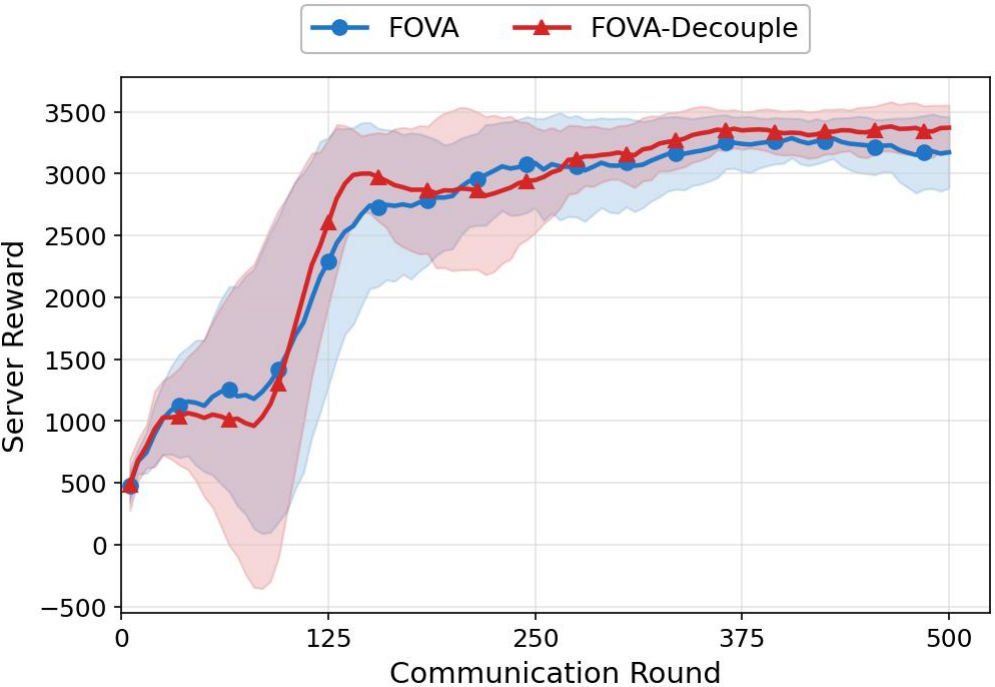}
  \vspace{-1mm}
  \centerline{\small (c) FOVA}
\end{minipage}
\hfill
\begin{minipage}{0.48\textwidth}
  \centering
  \includegraphics[width=\linewidth]{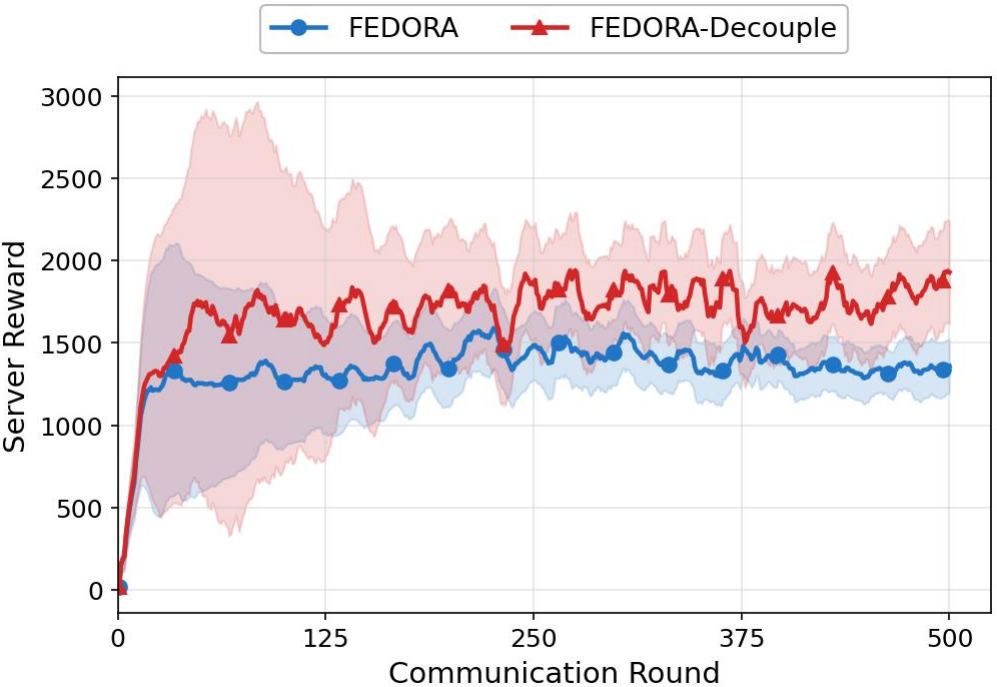}
  \vspace{-1mm}
  \centerline{\small (d) FEDORA}
\end{minipage}
\caption{End-to-end learning curves on \texttt{hopper-medium-v2} under the
archived mixed split. Each panel compares a shared method with the same method
+ Decoupled Aggregation; the embedded legacy label ``Decouple'' denotes this
aggregation-only change. Curves show mean server reward over five random seeds
and \(500\) communication rounds. This figure shows only the Hopper
trajectories; Table~\ref{tab:d4rl_decoupled_summary} reports all
\(3\times4=12\) environment--method pairs. The available source artifacts do
not record whether the shaded dispersion is a standard deviation, standard
error, or confidence interval, so the bands are not given an inferential
interpretation.}
\label{fig:d4rl_decoupled_curves}
\end{figure*}

\begin{table*}[!t]
\centering
\scriptsize
\setlength{\tabcolsep}{2.8pt}
\renewcommand{\arraystretch}{1.04}
\resizebox{0.72\textwidth}{!}{%
\begin{tabular}{@{}llcccc@{}}
\toprule
& & \multicolumn{2}{c}{Final} & \multicolumn{2}{c}{Last-5 average} \\
\cmidrule(lr){3-4}\cmidrule(l){5-6}
Environment & Family & Shared & + Dec. Agg. & Shared & + Dec. Agg. \\
\midrule
Hopper & FedAvg  & \(43.89\pm3.95\) & \(48.55\pm5.90\)
                  & \(42.31\pm3.38\) & \(43.31\pm4.57\) \\
       & FedProx & \(41.62\pm3.75\) & \(41.63\pm5.06\)
                  & \(41.06\pm3.28\) & \(41.86\pm4.42\) \\
       & FOVA    & \(48.09\pm4.33\) & \(52.09\pm6.33\)
                  & \(52.24\pm4.18\) & \(50.08\pm5.29\) \\
       & FEDORA  & \(46.90\pm4.22\) & \(58.14\pm7.06\)
                  & \(49.54\pm3.96\) & \(48.42\pm5.11\) \\
\midrule
HalfCheetah & FedAvg  & \(46.36\pm1.53\) & \(48.49\pm2.16\)
                       & \(47.62\pm1.29\) & \(47.29\pm1.69\) \\
            & FedProx & \(47.33\pm1.56\) & \(48.01\pm2.14\)
                       & \(49.34\pm1.33\) & \(48.72\pm1.74\) \\
            & FOVA    & \(44.71\pm1.48\) & \(45.12\pm2.01\)
                       & \(44.88\pm1.21\) & \(44.67\pm1.59\) \\
            & FEDORA  & \(45.29\pm1.49\) & \(45.66\pm2.03\)
                       & \(44.77\pm1.21\) & \(43.68\pm1.56\) \\
\midrule
Walker2d & FedAvg  & \(84.06\pm3.19\) & \(84.55\pm4.34\)
                    & \(83.56\pm4.01\) & \(83.34\pm5.28\) \\
         & FedProx & \(82.50\pm3.13\) & \(82.62\pm4.24\)
                    & \(76.31\pm3.66\) & \(77.33\pm4.90\) \\
         & FOVA    & \(74.96\pm2.85\) & \(79.82\pm4.09\)
                    & \(77.42\pm3.72\) & \(74.69\pm4.73\) \\
         & FEDORA  & \(79.81\pm3.03\) & \(80.26\pm4.12\)
                    & \(63.01\pm3.02\) & \(78.14\pm4.95\) \\
\bottomrule
\end{tabular}}
\caption{End-to-end normalized D4RL scores. All runs use \(K=5\) clients and
\(500\) communication rounds; values are mean \(\pm\) standard deviation over
five random seeds. ``+ Dec. Agg.'' changes the actor--critic aggregation
interface to separate module-specific vectors. Final is the evaluation at
round \(500\); Last-5 average is the mean of the final five reported
evaluations.}
\label{tab:d4rl_decoupled_summary}
\end{table*}

The mean Final score is higher with decoupled aggregation in all twelve matched
pairs. The largest endpoint
differences occur for FEDORA on Hopper
(\(+11.24\)) and FOVA on Walker2d (\(+4.86\)); the other pairs show smaller
endpoint changes. The Last-5 averages vary across method families and
environments, which separates the empirical message from a universal
performance claim: a module-specific aggregation interface can create
end-to-end opportunity, while the realized late-training outcome also depends
on the surrounding optimizer. Because only aggregate seed summaries are
available, these mean comparisons are not presented as significance tests.

\subsection{Controlled Empirical Profile Separation}
\label{app:controlled_profile_separation}

The archived controlled study forms Near, Moderate, and Strong client
populations on \texttt{hopper-medium-v2}. Its regime variable is the legacy
certificate-profile statistic
\[
 \mathrm{PV}_{\mathcal B}
 =
 \min_{a>0}
 \frac{\|\widehat{\mathcal B}_Q-a\widehat{\mathcal B}_\pi\|_2}
 {\|\widehat{\mathcal B}_Q\|_2+\varepsilon_w}.
\]
The archived text records the three PV thresholds and their results, but not
the complete population-construction algorithm.
The intrinsic profiles \(h_Q,h_\pi\) were not recorded for these runs.
Consequently, \(\mathrm{PV}_{\mathcal B}\) is retained as an
\emph{empirical profile-shape proxy}: it is neither
\(d_{\mathrm{rel}}(h_Q,h_\pi)\) nor the intrinsic ratio-dispersion
\(\chi_h\). Likewise, the reported weight distance is computed from the
legacy inverse-profile vectors
\(\widehat w_m\propto(\widehat{\mathcal B}_m+\varepsilon_w)^{-1}\), and the
reported proxy sharing excess is not identified with the current
\(\Gamma=V_{\mathrm{sh}}-V_{\mathrm{dec}}\) or \(\mathrm{Price}\).

\begin{table*}[!t]
\centering
\scriptsize
\setlength{\tabcolsep}{2.6pt}
\renewcommand{\arraystretch}{1.06}
\resizebox{0.80\textwidth}{!}{%
\begin{tabular}{@{}lccccc@{}}
\toprule
Regime & \(\mathrm{PV}_{\mathcal B}\) range
& \(\|\widehat w_Q-\widehat w_\pi\|_2\)
& Proxy excess & Final: S / D & Best: S / D \\
\midrule
Near & \(<0.3\)
& \(5.08{\times}10^{-12}\) & \(\approx0\)
& \(41.79{\pm}3.83\;/\;43.63{\pm}3.92\)
& \(46.88{\pm}3.12\;/\;47.19{\pm}3.27\) \\
Moderate & \([0.3,0.7)\)
& \(1.317{\pm}0.003\) & \(0.135{\pm}0.007\)
& \(45.20{\pm}3.91\;/\;49.82{\pm}3.82\)
& \(48.16{\pm}4.01\;/\;55.05{\pm}4.11\) \\
Strong & \(\geq0.7\)
& \(0.616\) & \(0.265\)
& \(41.13{\pm}3.17\;/\;42.90{\pm}4.21\)
& \(47.86{\pm}3.52\;/\;47.93{\pm}3.61\) \\
\bottomrule
\end{tabular}}
\caption{Controlled empirical profile-separation diagnostic. S denotes shared
FedAvg and D denotes FedAvg + Decoupled Aggregation. Return entries are mean
\(\pm\) standard deviation over five seeds. The Near proxy excess was reported
as \(-2.78\times10^{-17}\) and is shown as numerical zero. The archived source
provides dispersion for the Moderate proxy quantities but not for the Near or
Strong proxy quantities.}
\label{tab:controlled_profile_separation}
\end{table*}

Near proportionality coincides with virtually identical proxy weights and
numerical-zero proxy excess. The Moderate regime has positive proxy separation
and the largest Final and Best differences among the three populations. The
Strong regime has the largest proxy excess, but a smaller return difference;
its weight distance is also below the Moderate value. The labels Near,
Moderate, and Strong refer only to increasing
\(\mathrm{PV}_{\mathcal B}\); they do not impose an ordering on
\(\|\widehat w_Q-\widehat w_\pi\|_2\), proxy sharing excess, or return gain.
This controlled study illustrates that diagnostic-profile separation can
expose an aggregation opportunity, without asserting that stronger proxy
separation monotonically improves return or that the legacy proxy calibrates
the intrinsic \(h_m\).

\subsection{Scope of the Structural Guarantee}

Our results establish a structural separation at the level of the one-round,
module-wise aggregation risk
\(R_m^{\mathrm{full}}(w)=w^\top H_mw\).
They do not by themselves imply an end-to-end separation in final policy
return after multiple actor--critic rounds.

This scope is deliberate: aggregation is the primitive optimization interface
studied here. Translating its one-round risk into multi-round policy
performance requires additional actor--critic stability or contraction
conditions, together with control of target and occupancy drift, which are
not imposed in this analysis. Within the stated interface, the exact witness
establishes failure of universal client ordering and an unbounded relative
price of sharing, while the ordinary-local-SGD construction shows that a
client-local certificate can preserve enough relative geometry to realize the
structural advantage. Broader continuous-control task families, serially
dependent trajectory models, and explicitly time-varying target measures
remain useful settings for further calibration.

\subsection{Correlation Diagnostics on D4RL}
\label{subsec:d4rl_corr}
Section~\ref{subsec:transfer} quotes these diagnostics. They use the released
reconstruction of the D4RL federation rather than the archived runs of
App.~L1.1: IQL-based FedAvg with \(K=5\) clients, each holding \(120\)k
transitions that mix \texttt{medium-replay}, \texttt{medium} and
\texttt{expert} data with the expert share rising from \(10\%\) to \(80\%\)
across clients, and one local epoch per round. At rounds \(25\), \(100\) and
\(300\) of a single training seed on \texttt{hopper}, \texttt{halfcheetah} and
\texttt{walker2d}, we freeze the round-start parameters \(\theta^0\) and proxy
the ideal update \(\Delta_m^\star\) by the mean of \(8\) runs of the same local
schedule on the pooled data of all clients (critic: Bellman regression on the
federation data; actor: the IQL advantage-weighted fit on the same data). Each
client's local update is replicated \(8\) times with fresh minibatch order,
which gives \(\xi_{m,k}\), \(h_{m,k}\) and \(H_m\); the finite-replica noise of
the proxy and of the client means is estimated and subtracted. The client data
are not resampled, so \(H_m\) here is dataset-conditional and contains bias and
optimizer noise only.

Over the \(9\) task--checkpoint pairs and both modules, \(\kappa_m\) of
Proposition~\ref{thm:transfer} lies in \([1.67,2.76]\), off-diagonal entries
carry \(16\)--\(38\%\) of \(\|H_m\|_F\), and the diagonal rule
\(w\propto h_m^{-1}\) stays within \(3.0\%\) of the full-risk optimum (largest
ratio \(1.030\)). The best shared vector is within \(1.1\%\) of the decoupled
optimum in worst-module regret, so this split has nearly proportional profiles
and Theorem~\ref{thm:intrinsic_price} predicts little gain from decoupling
there, unlike the controlled construction of App.~J1. These are single-seed
diagnostics of one client split, not estimates of population constants.

\subsection{Twenty-Seed Controlled Comparison}
\label{subsec:twenty_seed}
Section~\ref{subsec:calibration} summarizes these runs. They repeat the
construction of App.~J1 and the protocol of Section~\ref{subsec:calibration}
under random seeds \(1,\dots,20\); Figure~\ref{fig:calibration} shows one
further run. For each seed the matrices \(H_m\) are measured from \(400\)
protocol replays, the best shared vector is found numerically (Dirichlet search
followed by local refinement of the worst-module ratio \eqref{eq:price}), and
every rule is scored by its worst-module relative regret. The heuristic rules
use the data quality \(q_k\propto\mathbb E_{\rho_k}[e^{A^\star}]\) and the
target mismatch \(\mathrm{TV}(\rho_k,\rho_m^\star)\).
Table~\ref{tab:twenty_seed} reports medians and interquartile ranges. The
certificate rule is below the best shared vector in all \(20\) seeds and below
the inverse-target-mismatch split in \(19\). Across seeds, \(\kappa_m\) has
median \(60.1\) (critic) and \(808\) (actor), off-diagonal entries carry
\(67\%\) and \(90\%\) of \(\|H_m\|_F\), and the diagonal rule with the true
\(h_m\) loses \(1.28\times\) and \(2.95\times\) against the full-risk optimum.

\begin{table}[t]
\centering
\small
\begin{tabular}{lc}
\toprule
Rule & Regret, median [IQR] \\
\midrule
FedAvg (uniform, shared) & 14.44 [14.14, 15.00] \\
Quality-weighted, shared & 21.57 [21.20, 22.27] \\
Critic by size, actor by \(q_k\) & 9.42 [9.24, 9.77] \\
Inverse target mismatch & 5.62 [5.51, 5.79] \\
Best shared (numerical) & 9.76 [9.66, 10.11] \\
Certificate plug-in (ours) & 2.38 [2.12, 3.21] \\
\bottomrule
\end{tabular}
\caption{Worst-module relative regret
\(\max_mR_m^{\mathrm{full}}(w_m)/V_{\mathrm{dec},m}\) over \(20\) seeds of
the App.~J1 construction; \(1\) is the module-specific optimum.}
\label{tab:twenty_seed}
\end{table}

\end{document}